%% file: main.tex
\documentclass[letterpaper,10pt,conference,dvips]{ieeeconf}  

\IEEEoverridecommandlockouts                              

\usepackage{graphics,graphicx} 
\usepackage{epsfig} 
\usepackage{amsmath} 
\usepackage{amssymb}  
\usepackage{enumerate}
\usepackage{flushend}
\usepackage{cite}
\usepackage{color}
\usepackage{float}
\usepackage{wasysym}

\def\ddth{\mbox{$\ddot{\theta}$}}

\def\dth{\mbox{$\dot{\theta}$}}

\def\bh{\mbox{\boldmath$h$}}

\def\bq{\mbox{\boldmath$q$}}

\def\bJ{\mbox{\boldmath$J$}}

\def\bM{\mbox{\boldmath$M$}}

\def\bK{\mbox{\boldmath$K$}}
\def\bv{\mbox{\boldmath$v$}}

\def\bI{\mbox{\boldmath$I$}}

\def\by{\mbox{\boldmath$y$}}

\def\bu{\mbox{\boldmath$u$}}

\def\blambda{\mbox{\boldmath$\lambda$}}
\def\bX{\mbox{\boldmath$X$}}

\def\bS{\mbox{\boldmath$S$}}

\def\bY{\mbox{\boldmath$Y$}}

\def\bPhi{\mbox{\boldmath$\Phi$}}
\def\bGamma{\mbox{\boldmath$\Gamma$}}

\def\mR{\mathbb{R}}

\title{\LARGE \bf
Stable Wheel Gait Generation for Planar X-shaped Walker\\
with Telescopic Legs Based on Asymmetric Impact Posture
}

\author{Fumihiko Asano$^1$, Mikito Komori$^1$, Taiki Sedoguchi$^1$ and Yanqiu Zheng$^2$
\thanks{This research was partially supported by Grant-in-Aid for Scientific Research (C) No. 23K03727, provided by the Japan Society for the Promotion of Science (JSPS).}
\thanks{$^1$F. Asano, M. Komori and T. Sedoguchi are with the Graduate School of Advanced Science and Technology, Japan Advanced Institute of Science and Technology, 1-1 Asahidai, Nomi, Ishikawa 923-1292, Japan
        {\tt\small \{fasano,s2310055,sedoguchi\}@jaist.ac.jp}}%
\thanks{$^2$Y. Zheng is with the Department of Mechanical Engineering, Ritsumeikan University, 1-1-1 Nojihigashi, Kusatsu, Shiga 525-8577, Japan {\tt\small zhengyq@fc.ritsumei.ac.jp}}%
}

\begin{document}

\maketitle
\thispagestyle{empty}
\pagestyle{empty}

\begin{abstract}
\input{abst}
\end{abstract}
\setlength{\arraycolsep}{2.pt}
\setlength{\abovedisplayskip}{5.5pt}
\setlength{\belowdisplayskip}{5.5pt}
\input{sec1}
\input{sec2}
\input{sec3}
\input{sec4_corrected}
\input{sec5}


\end{document}

%% file: abst.tex
This paper introduces a novel X-shaped walker with telescopic legs and investigates its control method with the aim of generating a stable wheel gait on a horizontal plane without using a reaction wheel. First, we outline a planar 6-DOF robot model with three control inputs, and describe the equations of motion and inelastic collision. Second, we design an output-following control system that smoothly controls the extension/contraction lengths of the legs and relative hip-joint angle to their target terminal values, and creates an asymmetric impact posture in the anteroposterior direction so that the robot can easily overcome the next potential barrier. The coefficients of the desired-time trajectory for each control output are updated with the position and velocity values immediately after each impact as the target initial values, so the generated leg motion and control inputs exhibit smooth time variation. The validity of the proposed gait generation method and the change trend of fundamental motion characteristics with respect to control parameters are investigated through numerical simulations.

%% file: sec1.tex
\section{INTRODUCTION}

The authors are studying the method of a novel bipedal locomotion called wheel gait \cite{Kieffer}, which is achieved by rotating the stance and swing legs in the same direction. The legged robot introduced as a control object was a model with near-linear characteristics, with the center of mass (COM) of the stance leg, swing leg, and reaction wheel sandwiched between them all being on the central axis \cite{Spong,Spong2}. This model also has special properties in that the angular velocity of the rear leg does not change during the collision phase for stance-leg exchange, and that the time integral of the control input for one step becomes zero in the steady gait \cite{ARM2023}. In our previous study \cite{ICRA2024}, we also achieved steady wheel gait generation on a horizontal plane using a 3-DOF model of a planar X-shaped walker in which two identical leg frames and a reaction wheel sandwiched between them were connected via a drive shaft passing through each center position. Although the generated motion has the advantage that there is no need to consider the clearance of the swing leg, it is fundamentally difficult to achieve because of the following mechanical contradiction. To generate motion, a relative hip-joint torque is applied between the stance and swing legs, and as a result, both legs are driven in opposite directions. In a wheel gait, however, both legs must rotate in the same direction. Although wheel gait generation was demonstrated using a reaction wheel, determining an initial state that yields periodic motion of the reaction wheel was challenging, and asymptotic stability was not established.

In order to solve this problem, in this paper, we propose a novel model of a planar X-shaped walker with telescopic legs and without a reaction wheel, and numerically show that stable wheel gait generation is easily achieved by controlling the extension and contraction of the legs and the relative hip-joint angle. Specifically, by controlling the rear leg length to become relatively long and the fore leg length to become relatively short in the impact posture, the entire COM will be closer to the landing point of the fore foot, and the robot can easily overcome the potential barrier that appears at the next mid-stance \cite{Hu2009,IROS2010,Dong,Li}. Since the impact posture is always the same, the only hybrid zero dynamics (HZD) for which convergence must be discussed is the angular velocity of the stance leg \cite{Grizzle}. First, we outline the model assumptions and develop the mathematical equations of motion and collision. Second, we design an output-following control system and desired-time trajectories. Third, we conduct numerical simulations to clarify the typical wheel gait and fundamental gait properties with respect to the system parameters.

\begin{figure}[!b]
\centering
\vspace*{-2mm}
\includegraphics[height=53mm]{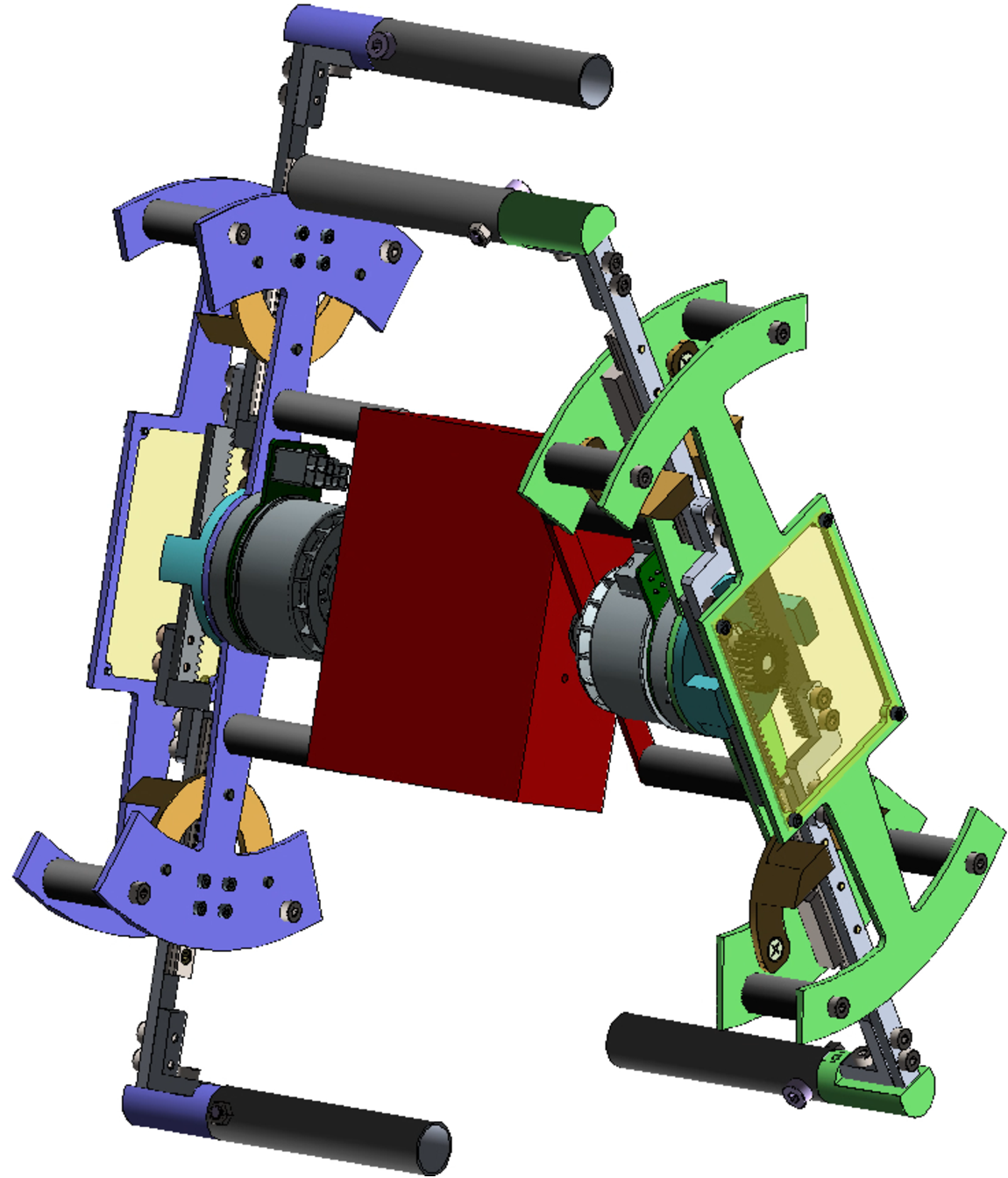}
\hspace*{1mm}
\includegraphics[height=53mm]{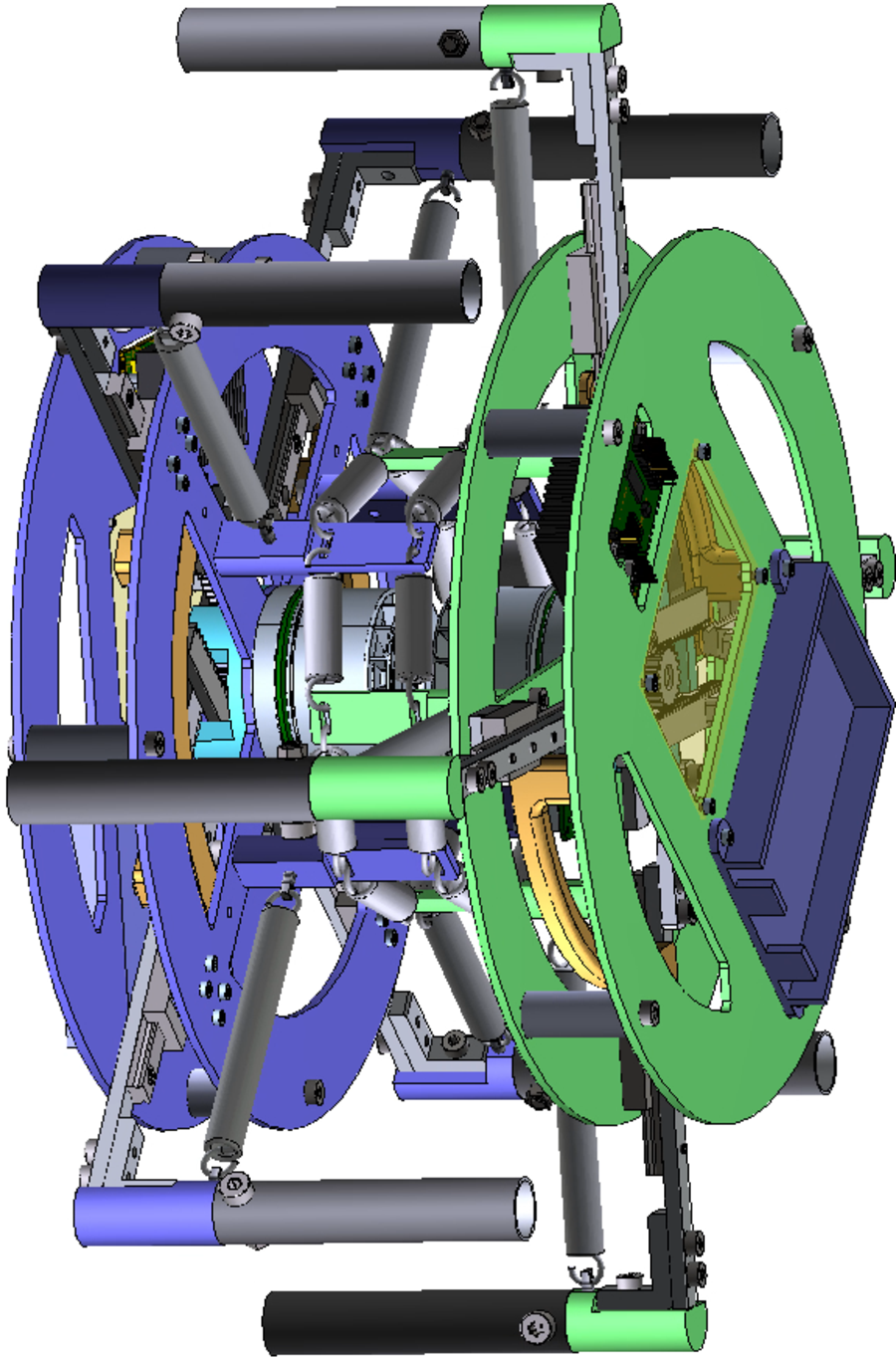}
\caption{Experimental X-shaped walker under development (left) and combination of two walkers (right)}
\label{fig1.01}
\end{figure}

Fig. \ref{fig1.01} left shows the blueprint of the X-shaped walker under development, and Fig. \ref{fig1.01} right shows a conceptual diagram of a multifunctional robot that combines two X-shaped walkers using a tensegrity structure. Our final goal is to create a multifunctional locomotion robot that can combine or separate the X-shaped walker as the minimal component depending on the environment and work purpose. This is an advanced legged locomotion system that can be combined in situations where multi-legged locomotion mode is advantageous, and separated when it is necessary to increase the number of robots and perform cooperative work. It is expected to be useful in a variety of situations. This paper provides a thorough discussion of the mathematical model and motion characteristics when the X-shaped walker moves independently.

%% file: sec2.tex
\section{MODELING}

\subsection{Equation of Motion}

\begin{figure}[!b]
\vspace*{-2.5mm}
\centering
\includegraphics[width=1.0\linewidth]{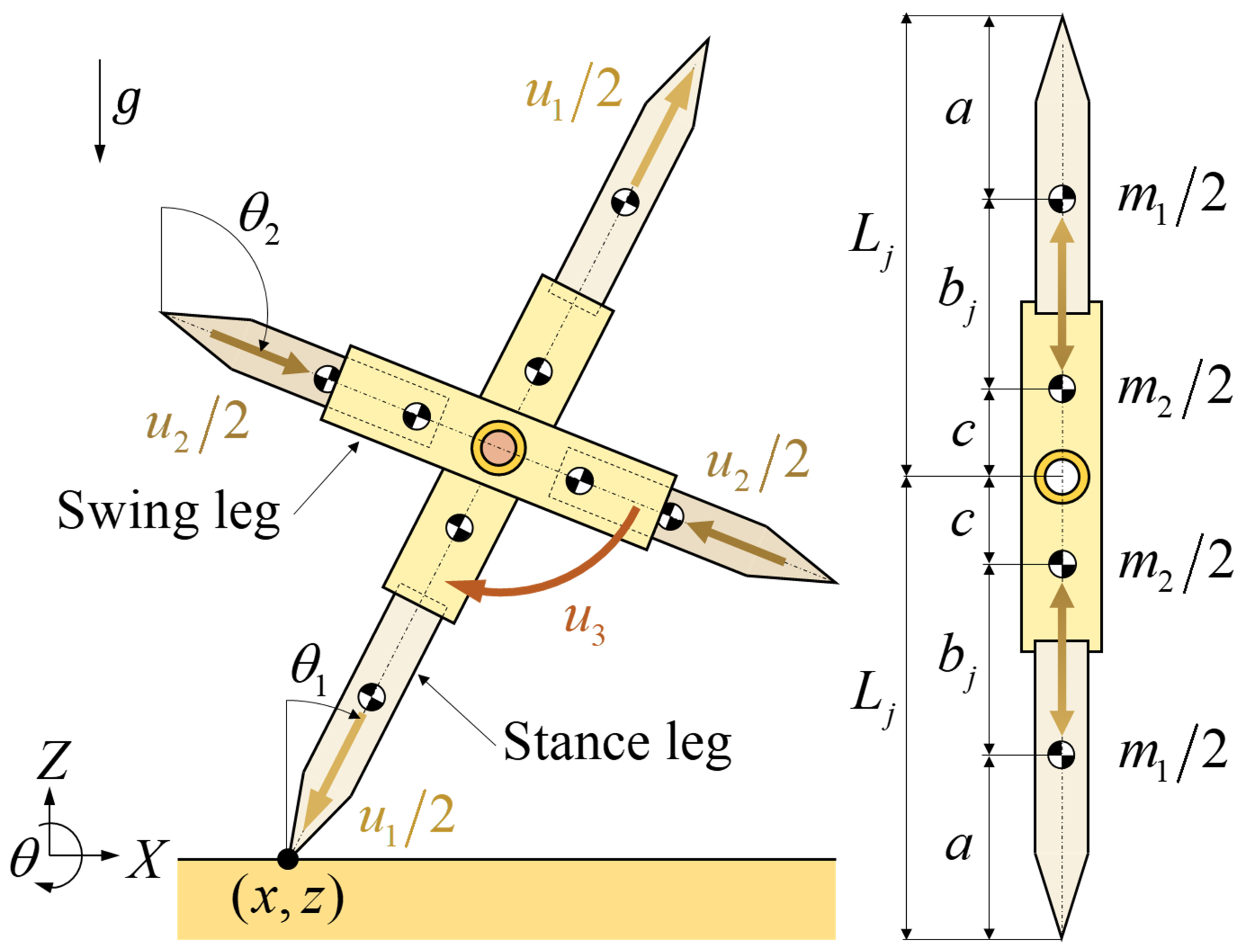}\\
\vspace*{-2mm}
\caption{Model of planar X-shaped walker with telescopic legs}
\label{fig2.01}
\end{figure}

In the following, the subscript $j \in \left\{ 1,2 \right\}$ shall represent the number of the leg frame; 1 for the stance leg, and 2 for the swing leg. Fig. \ref{fig2.01} left shows an overview of the planar telescopic-legged X-shaped walker treated in this paper, and Fig. \ref{fig2.01} right explains the detailed coordinate system of the leg frame $j$. Here, $(x,z)$ is the lower end position of the stance leg; $\theta_j$ is the absolute angle of the leg frame $j$; $b_j$ is the extension/contraction length of the leg frame $j$; the distance from the leg end to the mass $m_1/2$ is $a$; the distance from the mass $m_2/2$ to the rotational joint is $c$. Define the length from the rotational joint to the leg end as $L_j := a+b_j+c$. The total mass of one leg frame is $m_1+m_2$, and the total length of it is $2L_j$. Furthermore, around the rotational joint, it is possible to apply a control torque $u_3$ from the swing leg to the stance leg.

We assume that the robot has the following body structure and mechanism. Two straight base links with a mass of $m_2$ are connected via the rotary axis (hip joint) located at the same position as their COM, and two straight foot links with a mass of $m_1/2$ are attached on both sides of the base link so that they can extend and contract symmetrically along it. By using the internal transmission mechanism, it is possible to simultaneously apply a driving force to the telescopic joints on both sides, so that the two foot links move symmetrically in opposite directions. As a result of this symmetrical movement, the COM of each leg frame as a whole is always located at the same central position as the hip joint.

\begin{figure*}[!t]
\vspace*{1mm}
\centering
\includegraphics[width=0.95\linewidth]{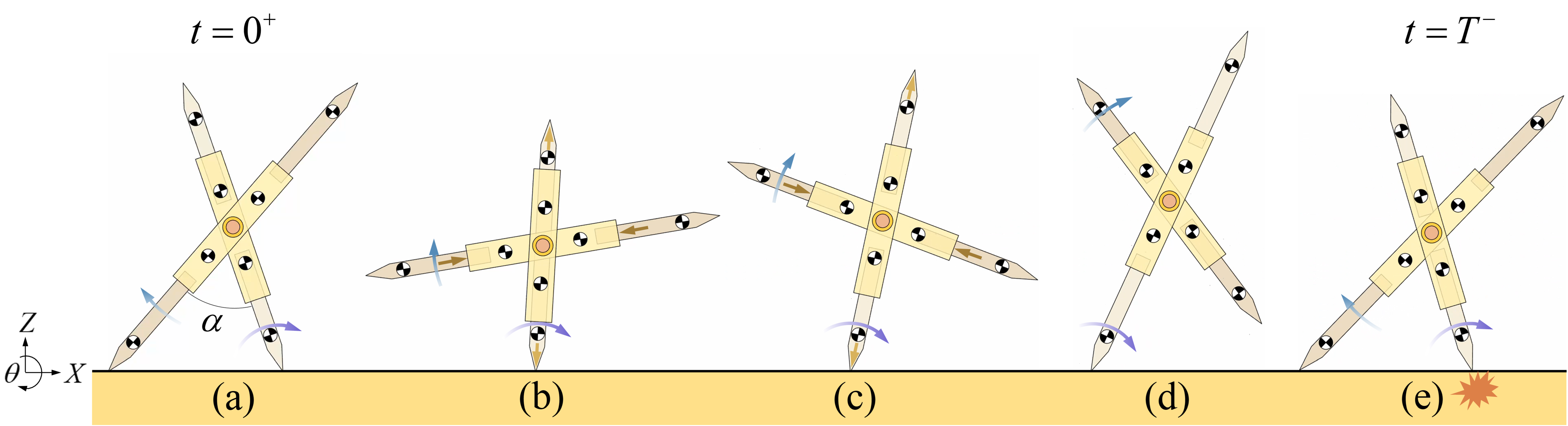}\\
\vspace*{-1.0mm}
\caption{Motion sequence in wheel gait for one step}
\label{fig2.02}
\vspace*{-2.0mm}
\end{figure*}

Let $\bq = 
\left[
\begin{array}{cccccc}
x & z & \theta_1 & \theta_2 & b_1 & b_2
\end{array}
\right]^{\mathrm{T}}
$ be the generalized coordinate vector. The robot equation of motion then becomes
\begin{equation}
\bM \ddot{\bq} + \bh = \bS \bu + \bJ_c^{\mathrm{T}} \blambda_c,
\label{eq2.01}
\end{equation}
where $\bM \in \mR^{6 \times 6}$ is the inertia matrix and $\bh \in \mR^6$ is the nonlinear velocity and gravity term vector. They are detailed as follows.
\begin{eqnarray}
\bM &=& 
\left[
\begin{array}{cccccc}
m & 0 & m L_1 \cos \theta_1 & 0 & m \sin \theta_1 & 0 \\
 & m & -m L_1 \sin \theta_1 & 0 & m \cos \theta_1 & 0 \\
 & & M_{33} & 0 & 0 & 0 \\
 & & & M_{44} & 0 & 0 \\
 & & & & m' & 0 \\
\mathrm{Sym.} & & & & & m_1
\end{array}
\right] \\
m &=& 2m_1+2m_2, \ \ m' = 3m_1 + 2m_2 \nonumber \\
M_{33} &=& 3m_1 (b_1+c)^2 + m_2 \left( 2b_1^2+4b_1 c+ 3 c^2 \right) +ma^2 \nonumber \\
& & + 2ma(b_1+c) \nonumber \\
M_{44} &=& m_1 \left( b_2 + c \right)^2 + m_2 c^2 \nonumber \\
\bh &=& 
\left[
\begin{array}{c}
m \dth_1 \left(
2 \dot{b}_1 \cos \theta_1 - L_1 \dth_1 \sin \theta_1 \right) \\
m \left(
g - L_1 \dth_1^2 \cos \theta_1 - 2 \dot{b}_1 \dth_1 \sin \theta_1
\right) \\
-mgL_1 \sin \theta_1 + 2 \dot{b}_1 \dth_1 \left(
ma + m' (b_1 + c)
\right) \\
2 m_1 \dot{b}_2 \dth_2 (b_2+c) \\
m g \cos \theta_1 - \left( ma+m' (b_1+c) \right) \dth_1^2 \\
-m_1 (b_2+c) \dth_2^2
\end{array}
\right]
\end{eqnarray}
The first term on the right side of Eq. (\ref{eq2.01}) is the control input vector, and is detailed as follows.
\begin{eqnarray}
\bS &=& 
\left[
\begin{array}{ccc}
0 & 0 & 0 \\
0 & 0 & 0 \\
0 & 0 & 1 \\
0 & 0 & -1 \\
1 & 0 & 0 \\
0 & 1 & 0
\end{array}
\right], \ \ 
\bu = \left[
\begin{array}{c}
u_1 \\
u_2 \\
u_3
\end{array}
\right]
\end{eqnarray}
Note that, however, $u_1$ and $u_2$ here refer to the total driving forces of the two telescopic joints of the stance leg and the swing leg, respectively. In Fig. \ref{fig2.01}, it is simply shown as $u_j/2$ to match the halved mass $m_1/2$, but in reality it is not equally distributed.

The second term on the right side of Eq. (\ref{eq2.01}) is the holonomic constraint force term, and the undetermined multiplier vector $\blambda_c \in \mR^2$ represents the ground reaction force vector. We assume that the stance foot is always in contact with the ground without sliding, and the velocity constraint conditions are specified as $\dot{x}=0$ and $\dot{z}=0$. By summarizing these, we obtain
\begin{equation}
\bJ_c \dot{\bq} = {\bold{0}}_{2 \times 1}, \ \ 
\bJ_c = 
\left[
\begin{array}{cccccc}
1 & 0 & 0 & 0 & 0 & 0 \\
0 & 1 & 0 & 0 & 0 & 0
\end{array}
\right].
\label{eq2.02}
\end{equation}
Following Eq. (\ref{eq2.01}) and the time derivative of Eq. (\ref{eq2.02}), we obtain
\begin{equation}
\blambda_c = - \bX_c^{-1}
\bJ_c \bM^{-1} \left(
\bS \bu - \bh
\right)
= \left[
\begin{array}{c}
F_x \\
F_z
\end{array}
\right],
\label{eq2.03}
\end{equation}
where $\bX_c := \bJ_c \bM^{-1} \bJ_c^{\mathrm{T}}$, and $F_x$ and $F_z$ are the $X$- and $Z$-direction components of the ground reaction force. A necessary condition for generating a stable wheel gait is that $F_z$ is always maintained at a positive value during motion. By substituting Eq. (\ref{eq2.03}) into Eq. (\ref{eq2.01}) and arranging it, we finally obtain
\begin{equation}
\bM \ddot{\bq} = \bY_c \left(
\bS \bu - \bh
\right),
\label{eq2.04}
\end{equation}
where $\bY_c := \bI_6 - \bJ_c^{\mathrm{T}} \bX_c^{-1} \bJ_c \bM^{-1}$.

\begin{figure}[!b]
\vspace*{-1mm}
\centering
\includegraphics[width=1.0\linewidth]{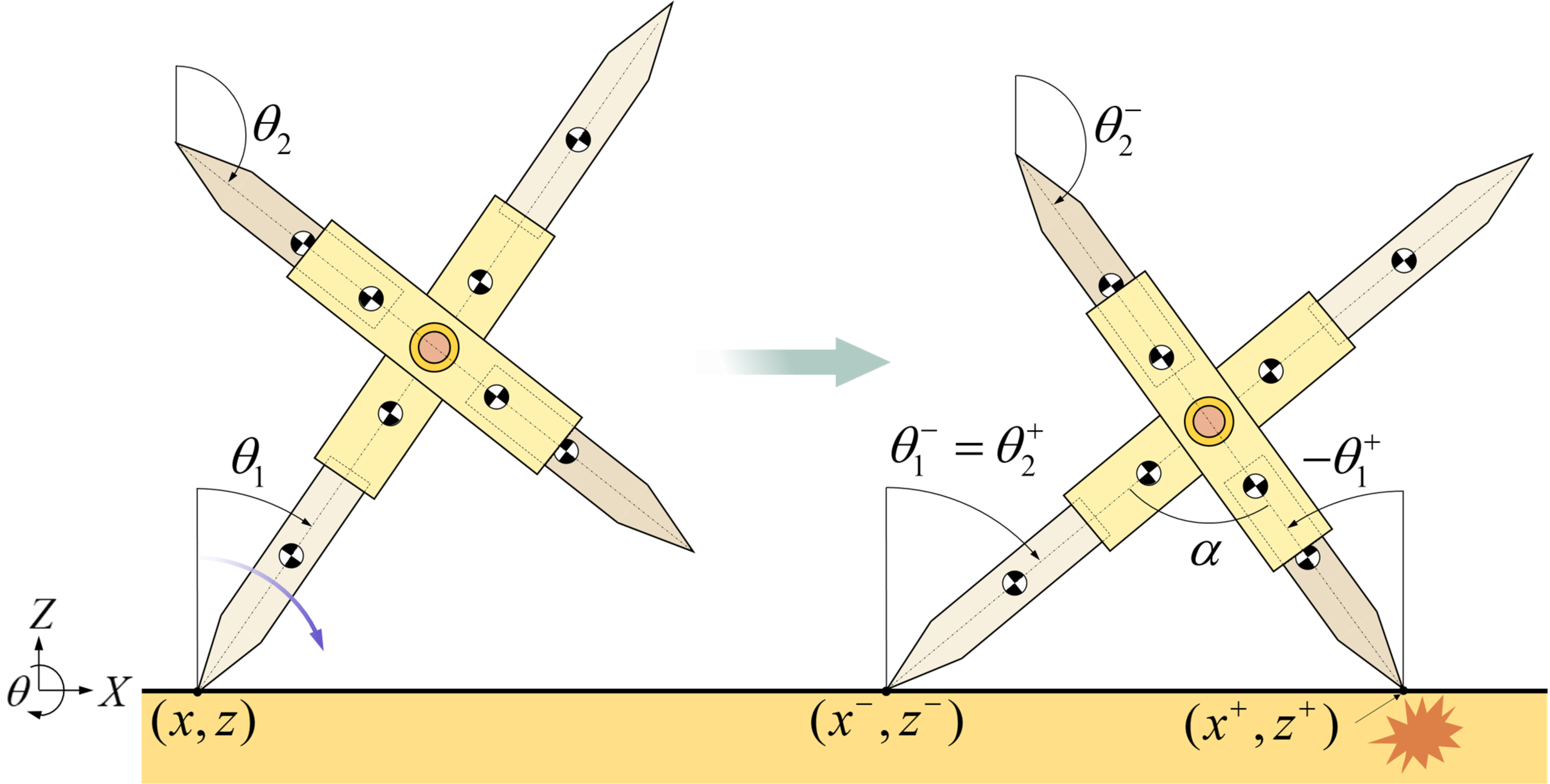}\\
\vspace*{-2mm}
\caption{Configuration at instant of stance-leg exchange}
\label{fig2.03}
\end{figure}

\subsection{Collision Equation for Stance-leg Exchange}

In this paper, we discuss a method for generating the wheel gait motion shown in Fig. \ref{fig2.02}. Let $t$ be the time parameter reset to zero at every instant of stance-leg exchange, and $T$ be the step period defined as the time interval from the stance-leg exchange to the next. The robot starts its movement from an asymmetric impact posture tilted forward at $t = 0$ as shown in Fig. \ref{fig2.02}(a), creates the next impact posture during the single support phase while rotating both the two leg frames clockwise, and falls down as a 1-DOF rigid body. We assume that, in each collision phase, the telescopic lengths of the rear and fore legs are controlled to $b_e$ and $b_s$, respectively ($b_s<b_e$), and the relative hip-joint angle $\theta_1-\theta_2$ is controlled to $\alpha-\pi$ with sufficient accuracy. We also assume that, when the swing leg lands at $t = T$ as shown in Fig. \ref{fig2.02}(e), the end position makes a completely inelastic collision with the ground without slipping or bouncing, and that the rear foot leaves the ground immediately after that.

By setting the coordinate system at the instant of fore-foot landing as shown in Fig. \ref{fig2.03}, the collision equation becomes
\begin{equation}
\bM \dot{\bq}^+ = \bM \dot{\bq}^- + \bJ_I^{\mathrm{T}} \blambda_I.
\label{eq2.05}
\end{equation}
Here, the superscripts ``$-$'' and ``$+$'' shall denote immediately before and immediately after impact, and $\blambda_I \in \mR^2$ represents the impulse vector determined as the zero-time integral of impulse force. The velocity constraint condition that should hold regarding the fore foot position immediately after landing becomes
\begin{equation}
\bJ_I \dot{\bq}^+ = \bold{0}_{2 \times 1},
\label{eq2.06}
\end{equation}
where the detail of the Jacobian matrix $\bJ_I$ is
\begin{equation}
\bJ_I = 
\left[
\begin{array}{cccccc}
1 & 0 & L_1^- \cos \theta_1^- & L_2^- \cos \theta_2^- & \sin \theta_1^- & \sin \theta_2^- \\
0 & 1 & -L_1^- \sin \theta_1^- & -L_2^- \sin \theta_2^- & \cos \theta_1^- & \cos \theta_2^-
\end{array}
\right].
\label{eq2.07}
\end{equation}
Following Eqs. (\ref{eq2.05}) and (\ref{eq2.06}), we obtain the velocity vector immediately after impact as
\begin{equation}
\dot{\bq}^+ = \left(
\bI_6 - \bM^{-1} \bJ_I^{\mathrm{T}} \left(
\bJ_I \bM^{-1} \bJ_I^{\mathrm{T}}
\right)^{-1} \bJ_I
\right) \dot{\bq}^-.
\label{eq2.08}
\end{equation}
After completing the above calculations, update each component in the $\bq^+$ and $\dot{\bq}^+$ vectors as follows, taking into account the stance-leg exchange.
\begin{equation}
\left[
\begin{array}{c}
x^+ \\
z^+ \\
\theta_1^+ \\
\theta_2^+ \\
b_1^+ \\
b_2^+
\end{array}
\right]
= 
\left[
\begin{array}{c}
0 \\
0 \\
\theta_2^- - \pi \\
\theta_1^- \\
b_2^- \\
b_1^-
\end{array}
\right], \ \ 
\left[
\begin{array}{c}
\dot{x}^+ \\
\dot{z}^+ \\
\dth_1^+ \\
\dth_2^+ \\
\dot{b}_1^+ \\
\dot{b}_2^+
\end{array}
\right]
= \left[
\begin{array}{cccccc}
0 & 0 & 0 & 0 & 0 & 0 \\
0 & 0 & 0 & 0 & 0 & 0 \\
0 & 0 & 0 & 1 & 0 & 0 \\
0 & 0 & 1 & 0 & 0 & 0 \\
0 & 0 & 0 & 0 & 0 & 1 \\
0 & 0 & 0 & 0 & 1 & 0
\end{array}
\right] \dot{\bq}^+
\end{equation}

In Eq. (\ref{eq2.08}), the relationship $\dth_1^+ = \dth_1^-$ holds; that is, even if the robot has telescopic legs or the impact posture is not symmetrical, the angular velocity of the rear leg does not change during the collision phase \cite{Kieffer,Spong,Spong2,ARM2023}. By combining this characteristic with the features of the output-following control system described in the next section, it is expected that a very smooth wheel gait will be generated.

%% file: sec3.tex
\section{CONTROL SYSTEM DESIGN}

\subsection{Input-output Linearization}

Let $\theta_H := \theta_1 - \theta_2$ be the relative hip-joint angle, and define the control-output vector as
\begin{equation}
\by := \bS^{\mathrm{T}} \bq = 
\left[
\begin{array}{c}
b_1 \\
b_2 \\
\theta_H
\end{array}
\right].
\end{equation}
The second-order derivative with respect to time then becomes
\begin{equation}
\ddot{\by} = \bS^{\mathrm{T}} \ddot{\bq} = 
\bS^{\mathrm{T}} \bM^{-1} \bY_c \left(
\bS \bu - \bh
\right).
\end{equation}
Define the desired control output vector as
\begin{equation}
\by_{\mathrm{d}} (t) = 
\left[
\begin{array}{c}
b_{1\mathrm{d}}(t) \\
b_{2\mathrm{d}}(t) \\
\theta_{H\mathrm{d}}(t)
\end{array}
\right].
\end{equation}
Then, we can determine the control input for achieving $\by \rightarrow \by_{\mathrm{d}}(t)$ as
\begin{eqnarray}
\bu &=& \left( \bS^{\mathrm{T}} \bM^{-1} \bY_c \bS \right)^{-1} \left(
\bv + \bS^{\mathrm{T}} \bM^{-1} \bY_c \bh
\right), \\
\bv &=& \ddot{\by}_{\mathrm{d}}(t) + \bK_D \left(
\dot{\by}_{\mathrm{d}}(t) - \dot{\by}
\right) + \bK_P \left(
{\by}_{\mathrm{d}}(t) - \by
\right),
\end{eqnarray}
where $\bK_D = k_d \bI_3$ is the derivative gain matrix, $\bK_P = k_p \bI_3$ is the proportional gain matrix, $k_d$ and $k_p$ are positive constants, and $\bv$ is the desired acceleration command signal vector.

\subsection{Design of Desired-time Trajectories}

Let $T_{\mathrm{set}}$ be the target settling time. In the wheel gait generation, we consider the following control strategy. At $t = 0$ or immediately after stance-leg exchange, $b_1$ is $b_s$, $b_2$ is $b_e$, and $\theta_H$ is $-\alpha$. Then, we smoothly expand $b_1$ to reach $b_e$ and contract $b_2$ to reach $b_s$ at $t = T_{\rm set}$. We also smoothly control $\theta_H$ to reach $\alpha - \pi$ at $t =T_{\rm set}$. 
When achieving limit cycle walking by performing control to follow desired-time trajectories, a problem always arises; a very large control input is generated due to the tracking error between the actual speed and its target value immediately after stance-leg exchange. To solve this problem, we set the target initial position and velocity values to their actual values immediately after stance-leg exchange. The target acceleration values are, however, set to zero.
\begin{eqnarray*}
b_{1\mathrm{d}}(0) &=& b_1^+, \ \ \dot{b}_{1\mathrm{d}}(0) = \dot{b}_1^+, \ \ \ddot{b}_{1\mathrm{d}}(0) = 0 \\
b_{2\mathrm{d}}(0) &=& b_2^+, \ \ \dot{b}_{2\mathrm{d}}(0) = \dot{b}_2^+, \ \ \ddot{b}_{2\mathrm{d}}(0) = 0 \\
\theta_{H\mathrm{d}}(0) &=& \theta_H^+, \ \ \dth_{H\mathrm{d}}(0) = \dth_H^+, \ \ \ddth_{H\mathrm{d}}(0) = 0
\end{eqnarray*}
We also set their target terminal values to the followings.
\begin{eqnarray*}
b_{1\mathrm{d}}(T_{\mathrm{set}}) &=& b_e, \ \ \dot{b}_{1\mathrm{d}}(T_{\mathrm{set}}) = 0, \ \ \ddot
{b}_{1\mathrm{d}}(T_{\mathrm{set}}) = 0 \\
b_{2\mathrm{d}}(T_{\mathrm{set}}) &=& b_s, \ \ \dot{b}_{2\mathrm{d}}(T_{\mathrm{set}}) = 0, \ \ \ddot
{b}_{2\mathrm{d}}(T_{\mathrm{set}}) = 0 \\
\theta_{H\mathrm{d}}(T_{\mathrm{set}}) &=& \alpha - \pi, \ \ \dth_{H\mathrm{d}}(T_{\mathrm{set}}) = 0, \ \ \ddth_{H\mathrm{d}}(T_{\mathrm{set}}) = 0
\end{eqnarray*}
After $T_{\rm set}$, each control output is fixed to maintain its target terminal value, and the robot falls down as a 1-DOF rigid body. As desired-time trajectories that satisfy the above conditions, we introduce the following fifth-order functions for the control outputs.
\begin{eqnarray}
b_{1{\rm d}}(t) &=& 
\left\{
\begin{array}{ll}
\sum_{k=0}^{5} \xi_{k} t^{k} & \left( 0 \leq t < T_{\rm set} \right) \\
b_e & \left( t \geq T_{\rm set} \right)
\end{array}
\right. \\
b_{2{\rm d}}(t) &=& 
\left\{
\begin{array}{ll}
\sum_{k=0}^{5} \eta_{k} t^{k} & \left( 0 \leq t < T_{\rm set} \right) \\
b_s & \left( t \geq T_{\rm set} \right)
\end{array}
\right. \\
\theta_{H{\rm d}}(t) &=& 
\left\{
\begin{array}{ll}
\sum_{k=0}^{5} \zeta_{k} t^{k} & \left( 0 \leq t < T_{\rm set} \right) \\
\alpha - \pi & \left( t \geq T_{\rm set} \right)
\end{array}
\right.
\end{eqnarray}
The coefficients in the above equations can be determined as
\begin{equation}
\left[
\begin{array}{ccc}
\xi_2 & \eta_2 & \zeta_2 \\
\xi_1 & \eta_1 & \zeta_1 \\
\xi_0 & \eta_0 & \zeta_0
\end{array}
\right] = \left[
\begin{array}{ccc}
0 & 0 & 0 \\
\dot{b}_1^+ & \dot{b}_2^+ & \dth_H^+ \\
b_1^+ & b_2^+ & \theta_H^+
\end{array}
\right], \ \ 
\left[
\begin{array}{ccc}
\xi_5 & \eta_5 & \zeta_5 \\
\xi_4 & \eta_4 & \zeta_4 \\
\xi_3 & \eta_3 & \zeta_3
\end{array}
\right] = \bPhi^{-1} \bGamma,
\end{equation}
where
\begin{eqnarray}
\bPhi &=&
\left[
\begin{array}{ccc}
T_{\rm set}^5 & T_{\rm set}^4 & T_{\rm set}^3 \\
5 T_{\rm set}^4 & 4 T_{\rm set}^3 & 3 T_{\rm set}^2 \\
20 T_{\rm set}^3 & 12 T_{\rm set}^2 & 6 T_{\rm set}
\end{array}
\right], \\
\bGamma &=& 
\left[
\begin{array}{ccc}
b_e - \dot{b}_1^{+} T_{\rm set} - b_1^+ & - \dot{b}_1^{+} & 0 \\
b_s - \dot{b}_2^{+} T_{\rm set} - b_2^+ & - \dot{b}_2^{+} & 0 \\
\alpha - \pi - \dth_H^{+} T_{\rm set} - \theta_H^+ & - \dth_H^{+} & 0
\end{array}
\right]^{\rm T}.
\end{eqnarray}
In this paper, one of the necessary conditions for stable wheel gait generation is that $T_{\rm set}$ is always shorter than $T$, that is, the output settling control to the target terminal values is completed by the instant of the next fore-foot landing.

%% file: sec4_corrected.tex
\section{WHEEL GAIT ANALYSIS}

\subsection{Preliminaries to Analysis}

The energy efficiency of the generated wheel gait can be evaluated in terms of specific resistance (SR). Define the mean input power, $p$, as the time average of the sum of the absolute mechanical powers of the actuators:
\begin{equation}
p := \frac{1}{T} \int_{0^+}^{T^-} \left(
\left|
\dot{b}_1 u_1
\right| + 
\left|
\dot{b}_2 u_2
\right| + 
\left|
\dth_H u_3
\right|
\right) {\rm d}t.
\label{eq4.01}
\end{equation}
Then SR is defined as ${\rm SR} := p / (mgv)$, where $m$ is the total mass of the robot and $v$ is the walking speed, calculated as the step length divided by the step period. SR is the dimensionless ratio of the integral of the summed absolute actuator powers over one step to the product of the robot weight and the step length. A smaller value indicates higher gait efficiency under this measure. The step length, $\Delta x$, is defined as the distance between the rear and fore feet at impact. Assuming that all control outputs settle to their respective target terminal values with sufficient accuracy, the step length can be calculated using the law of cosines as
\begin{eqnarray}
\left( \Delta x \right)^2 &=& 
\left( a + b_e + c \right)^2 + \left( a + b_s + c \right)^2 \nonumber \\
& & - 2 \left( a + b_e + c \right) \left( a + b_s + c \right) \cos \alpha.
\label{eq4.02}
\end{eqnarray}
For $0 < \alpha < \pi$ and fixed positive leg lengths, the partial derivative of $\Delta x$ with respect to $\alpha$ is
\begin{equation}
\frac{\partial \Delta x}{\partial \alpha} = \frac{\left( a + b_e + c \right) \left( a + b_s + c \right) \sin \alpha}{\Delta x} > 0,
\label{eq4.03}
\end{equation}
which shows that $\Delta x$ increases monotonically with $\alpha$.

\subsection{Typical Wheel Gait}

\begin{figure}[!t]
\vspace*{1mm}
\centering
\scalebox{0.65}{
\input{fig01a}}\\
\vspace*{-1mm}
{\footnotesize (a) Angular position}\\
\vspace*{1mm}
\scalebox{0.65}{
\input{fig01b}}\\
\vspace*{-1mm}
{\footnotesize (b) Telescopic length}\\
\vspace*{1mm}
\scalebox{0.65}{
\input{fig01c}}\\
\vspace*{-1mm}
{\footnotesize (c) Control input (expansion and contraction force)}\\
\vspace*{1mm}
\scalebox{0.65}{
\input{fig01d}}\\
\vspace*{-1mm}
{\footnotesize (d) Control input (hip-joint torque)}\\
\vspace*{1mm}
\scalebox{0.65}{
\input{fig01e}}\\
\vspace*{-1mm}
{\footnotesize (e) Ground reaction force}\\
\vspace*{-2mm}
\caption{Simulation results of stable wheel gait generation of telescopic-legged X-shaped walker}
\label{fig4.01}
\vspace*{-2mm}
\end{figure}
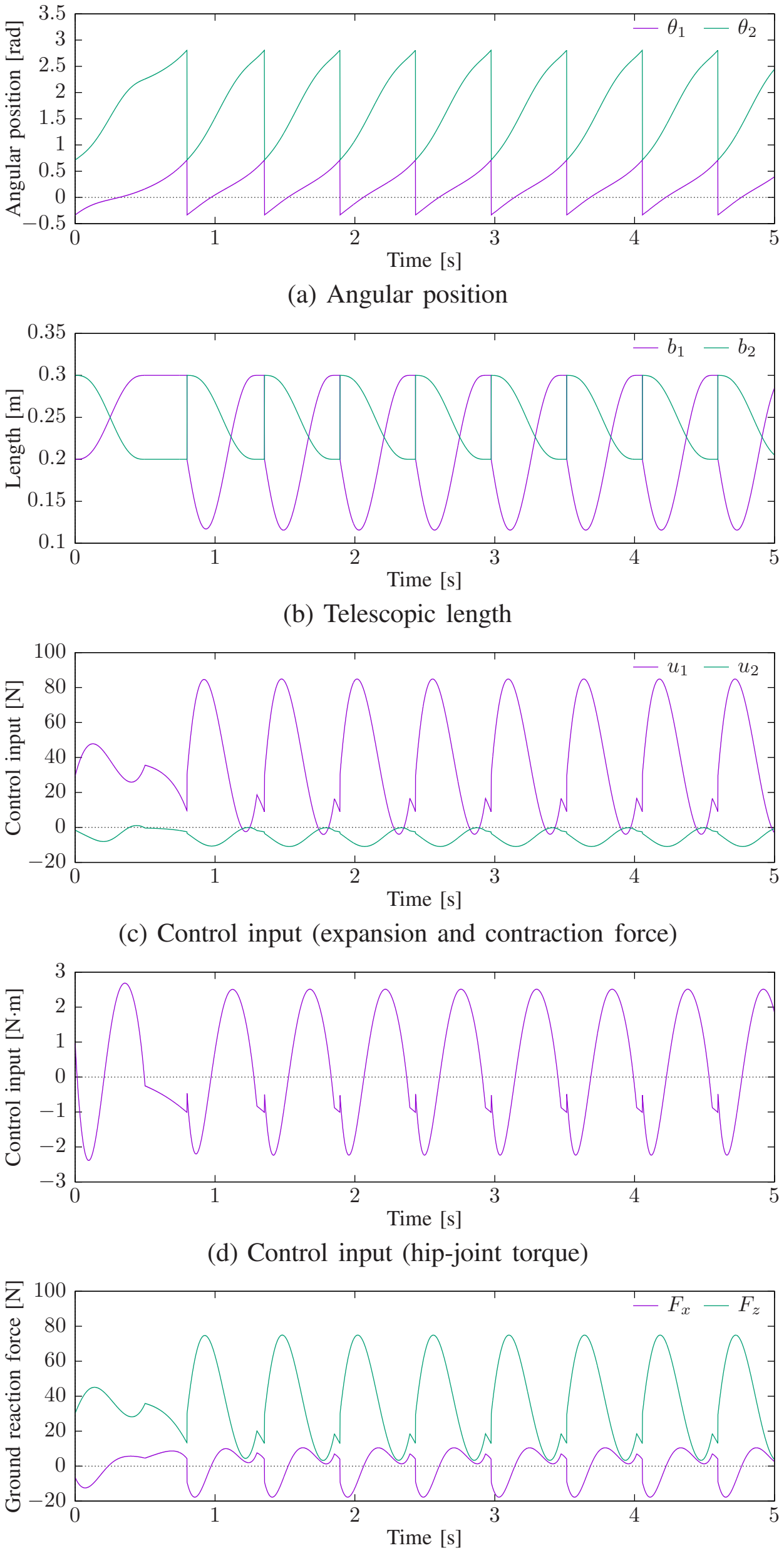

Fig. \ref{fig4.01} shows the simulation results of wheel gait generation for the planar X-shaped walker. The panels show (a) the angular positions of the legs, (b) the telescopic lengths, (c) the control input forces, $u_1$ and $u_2$, (d) the control input torque, $u_3$, and (e) the ground reaction forces. The physical and control parameters are listed in Table \ref{table01}. The initial state was set as
\begin{equation}
\bq(0) = \left[
\begin{array}{c}
0 \\
0 \\
\tan^{-1} 
\left(
\frac{L_2 \cos \alpha - L_1}{L_2 \sin \alpha}
\right)
\\
\tan^{-1} 
\left(
\frac{L_2 \cos \alpha - L_1}{L_2 \sin \alpha}
\right) + \alpha \\
b_s \\
b_e
\end{array}
\right], \ \ 
\dot{\bq}(0) = \left[
\begin{array}{c}
0 \\
0 \\
\dth_1(0) \\
\dth_1(0) \\
0 \\
0
\end{array}
\right],
\label{eq4.04}
\end{equation}
where $\dth_1(0)$ is the initial angular velocity, which was set to $2.0$ [rad/s] to provide sufficient initial velocity to overcome the first potential barrier in this simulation. The simulation results demonstrate that a stable wheel gait can be generated on the horizontal plane. Figs. \ref{fig4.01}(c) and (d) show that smooth control inputs within each single-support phase were obtained by resetting the initial positions and velocities of the desired trajectories to their actual values immediately after each stance-leg exchange. This resetting eliminates the initial position and velocity tracking errors. The ground reaction forces also vary smoothly within each single-support phase, as shown in Fig. \ref{fig4.01}(e). A characteristic feature of the leg motion is the transient contraction of the new stance leg immediately after each stance-leg exchange, as shown in Fig. \ref{fig4.01}(b), before it extends toward its target length. This transient motion is consistent with the impact-induced changes in velocity. The possibility of improving energy efficiency and generating running gaits by introducing elastic elements into the telescopic joints remains a subject for future work.

\begin{table}[!t]
\vspace*{2mm}
\caption{Physical and control parameters}
\label{table01}
\centering
\renewcommand{\arraystretch}{1.3}
\small
\begin{tabular}{ccc} \hline
$m_1$ & 1.0 & kg \\
$m_2$ & 1.0 & kg \\
$a$ & 0.1 & m \\
$c$ & 0.1 & m \\
$\alpha$ & $\frac{\pi}{3}$ & rad \\
\hline
\end{tabular} 
\hspace*{1.0mm}
\begin{tabular}{ccc} \hline
$T_{\mathrm{set}}$ & 0.5 & s \\
$b_s$ & 0.2 & m \\
$b_e$ & 0.3 & m \\
$k_d$ & 100 & s$^{-1}$ \\
$k_p$ & 2500 & s$^{-2}$ \\
\hline
\end{tabular}
\vspace*{-3mm}
\end{table}

\subsection{Effect of $\alpha$ and $T_{\rm set}$}

\begin{figure}[!t]
\vspace*{1mm}
\centering
\scalebox{0.65}{
\input{fig02a}}\\
\vspace*{-1mm}
{\footnotesize (a) Step period}\\
\vspace*{1mm}
\scalebox{0.65}{
\input{fig02c}}\\
\vspace*{-1mm}
{\footnotesize (b) Walking speed}\\
\vspace*{1mm}
\scalebox{0.65}{
\input{fig02d}}\\
\vspace*{-1mm}
{\footnotesize (c) Specific resistance}\\
\vspace*{-2mm}
\caption{Gait descriptors in generated wheel gaits for seven values of $T_{\rm set}$ with respect to $\alpha$}
\label{fig4.02}
\end{figure}
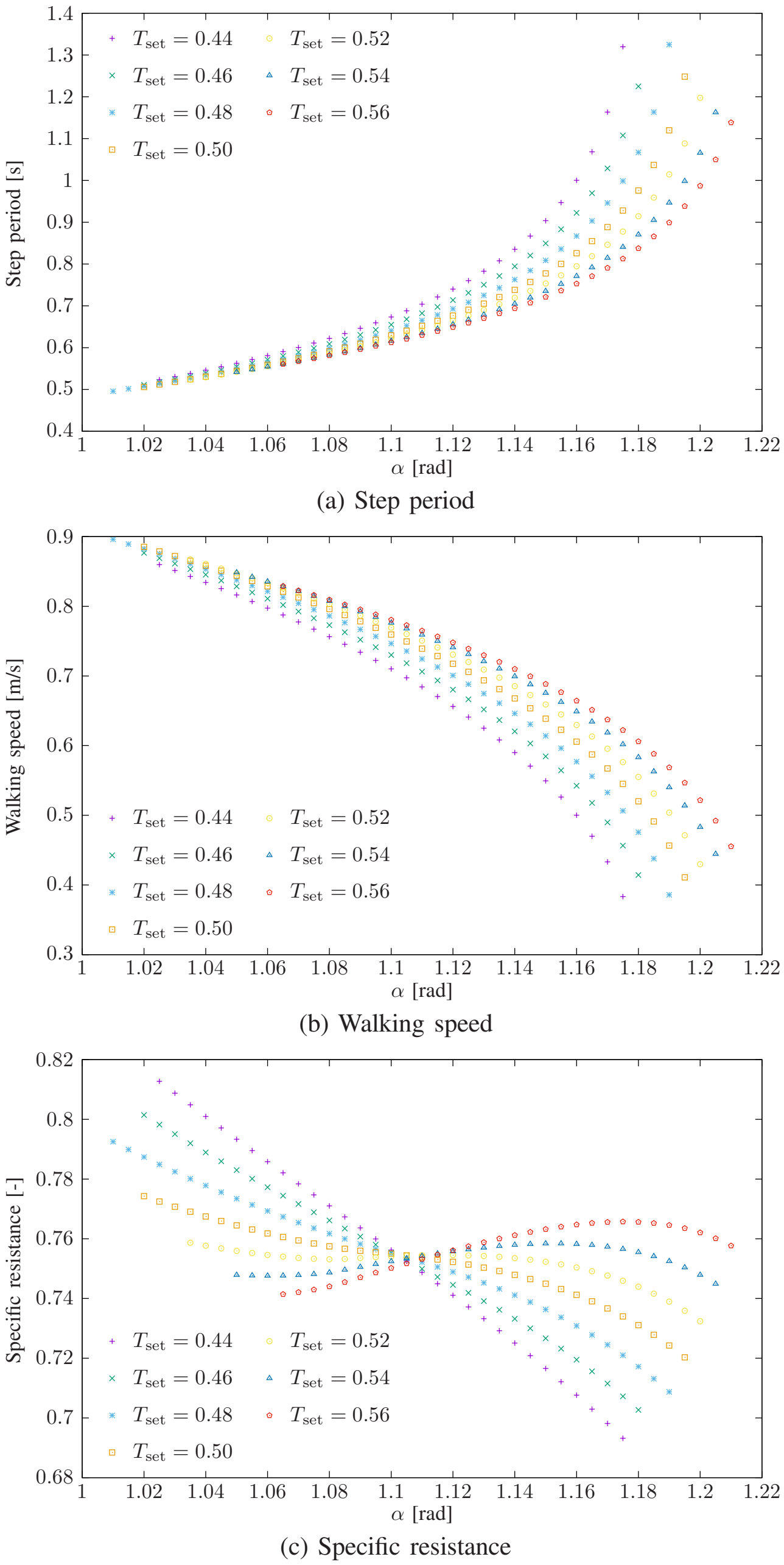

Fig. \ref{fig4.02} shows (a) the step period, (b) the walking speed, and (c) the specific resistance of the generated wheel gaits as functions of $\alpha$ for seven values of $T_{\rm set}$. The other system parameters were set to the values listed in Table \ref{table01}. The generated wheel gaits exhibited numerical convergence to period-1 motions. A gait was regarded as successful only if the following three conditions were satisfied.
\begin{itemize}
\item The step period was no shorter than the desired settling time, that is, $T \geq T_{\rm set}$.
\item The vertical ground reaction force of the stance leg, $F_z$, remained positive throughout the single-support phase.
\item After taking off immediately following stance-leg exchange, the rear foot did not touch the ground again during the single-support phase.
\end{itemize}

The step period increases monotonically with $\alpha$ for all seven values of $T_{\rm set}$. Although the step length also increases with $\alpha$, as shown by Eq. (\ref{eq4.03}), the relative increase in the step period exceeds that in the step length, resulting in a monotonic decrease in the walking speed. Under the output-following control law described in the previous section, the control outputs settled to their respective target terminal values with sufficient accuracy, and the step lengths agreed with the theoretical values given by Eq. (\ref{eq4.02}). The step-length results are therefore omitted. Over the parameter range considered, increasing $\alpha$ places the center of mass farther behind the new stance foot immediately after impact, making the subsequent passage over the stance foot more difficult. This geometric effect is consistent with the observed increase in the step period.

The SR shown in Fig. \ref{fig4.02}(c) exhibits a more complex dependence on $\alpha$. For smaller values of $T_{\rm set}$, SR tends to decrease monotonically with increasing $\alpha$, whereas for larger values of $T_{\rm set}$, it first increases and then decreases. For all seven values of $T_{\rm set}$, SR tends to be approximately 0.76 at $\alpha \approx 1.1$ [rad]. The relatively large SR values suggest that there is room for improving the energy efficiency of the generated wheel gaits.

For larger values of $T_{\rm set}$, the settling-time condition imposes a larger lower bound on the step period and consequently increases the minimum feasible value of $\alpha$ over the range considered. Reducing $T_{\rm set}$ relaxes this condition and allows shorter step periods. However, at sufficiently small $\alpha$, the faster motion causes the predicted vertical ground reaction force to become negative during the single-support phase, indicating a loss of feasibility under the assumed ground-contact constraint.

%% file: fig01a.tex
\begingroup
  \makeatletter
  \providecommand\color[2][]{%
    \GenericError{(gnuplot) \space\space\space\@spaces}{%
      Package color not loaded in conjunction with
      terminal option `colourtext'%
    }{See the gnuplot documentation for explanation.%
    }{Either use 'blacktext' in gnuplot or load the package
      color.sty in LaTeX.}%
    \renewcommand\color[2][]{}%
  }%
  \providecommand\includegraphics[2][]{%
    \GenericError{(gnuplot) \space\space\space\@spaces}{%
      Package graphicx or graphics not loaded%
    }{See the gnuplot documentation for explanation.%
    }{The gnuplot epslatex terminal needs graphicx.sty or graphics.sty.}%
    \renewcommand\includegraphics[2][]{}%
  }%
  \providecommand\rotatebox[2]{#2}%
  \@ifundefined{ifGPcolor}{%
    \newif\ifGPcolor
    \GPcolortrue
  }{}%
  \@ifundefined{ifGPblacktext}{%
    \newif\ifGPblacktext
    \GPblacktexttrue
  }{}%
  \let\gplgaddtomacro\g@addto@macro
  \gdef\gplbacktext{}%
  \gdef\gplfronttext{}%
  \makeatother
  \ifGPblacktext
    \def\colorrgb#1{}%
    \def\colorgray#1{}%
  \else
    \ifGPcolor
      \def\colorrgb#1{\color[rgb]{#1}}%
      \def\colorgray#1{\color[gray]{#1}}%
      \expandafter\def\csname LTw\endcsname{\color{white}}%
      \expandafter\def\csname LTb\endcsname{\color{black}}%
      \expandafter\def\csname LTa\endcsname{\color{black}}%
      \expandafter\def\csname LT0\endcsname{\color[rgb]{1,0,0}}%
      \expandafter\def\csname LT1\endcsname{\color[rgb]{0,1,0}}%
      \expandafter\def\csname LT2\endcsname{\color[rgb]{0,0,1}}%
      \expandafter\def\csname LT3\endcsname{\color[rgb]{1,0,1}}%
      \expandafter\def\csname LT4\endcsname{\color[rgb]{0,1,1}}%
      \expandafter\def\csname LT5\endcsname{\color[rgb]{1,1,0}}%
      \expandafter\def\csname LT6\endcsname{\color[rgb]{0,0,0}}%
      \expandafter\def\csname LT7\endcsname{\color[rgb]{1,0.3,0}}%
      \expandafter\def\csname LT8\endcsname{\color[rgb]{0.5,0.5,0.5}}%
    \else
      \def\colorrgb#1{\color{black}}%
      \def\colorgray#1{\color[gray]{#1}}%
      \expandafter\def\csname LTw\endcsname{\color{white}}%
      \expandafter\def\csname LTb\endcsname{\color{black}}%
      \expandafter\def\csname LTa\endcsname{\color{black}}%
      \expandafter\def\csname LT0\endcsname{\color{black}}%
      \expandafter\def\csname LT1\endcsname{\color{black}}%
      \expandafter\def\csname LT2\endcsname{\color{black}}%
      \expandafter\def\csname LT3\endcsname{\color{black}}%
      \expandafter\def\csname LT4\endcsname{\color{black}}%
      \expandafter\def\csname LT5\endcsname{\color{black}}%
      \expandafter\def\csname LT6\endcsname{\color{black}}%
      \expandafter\def\csname LT7\endcsname{\color{black}}%
      \expandafter\def\csname LT8\endcsname{\color{black}}%
    \fi
  \fi
    \setlength{\unitlength}{0.0500bp}%
    \ifx\gptboxheight\undefined%
      \newlength{\gptboxheight}%
      \newlength{\gptboxwidth}%
      \newsavebox{\gptboxtext}%
    \fi%
    \setlength{\fboxrule}{0.5pt}%
    \setlength{\fboxsep}{1pt}%
    \definecolor{tbcol}{rgb}{1,1,1}%
\begin{picture}(7200.00,2520.00)%
    \gplgaddtomacro\gplbacktext{%
      \csname LTb\endcsname
      \put(504,448){\makebox(0,0)[r]{\strut{}$-0.5$}}%
      \put(504,690){\makebox(0,0)[r]{\strut{}$0$}}%
      \put(504,931){\makebox(0,0)[r]{\strut{}$0.5$}}%
      \put(504,1173){\makebox(0,0)[r]{\strut{}$1$}}%
      \put(504,1414){\makebox(0,0)[r]{\strut{}$1.5$}}%
      \put(504,1656){\makebox(0,0)[r]{\strut{}$2$}}%
      \put(504,1897){\makebox(0,0)[r]{\strut{}$2.5$}}%
      \put(504,2139){\makebox(0,0)[r]{\strut{}$3$}}%
      \put(504,2380){\makebox(0,0)[r]{\strut{}$3.5$}}%
      \put(588,308){\makebox(0,0){\strut{}$0$}}%
      \put(1877,308){\makebox(0,0){\strut{}$1$}}%
      \put(3165,308){\makebox(0,0){\strut{}$2$}}%
      \put(4454,308){\makebox(0,0){\strut{}$3$}}%
      \put(5742,308){\makebox(0,0){\strut{}$4$}}%
      \put(7031,308){\makebox(0,0){\strut{}$5$}}%
    }%
    \gplgaddtomacro\gplfronttext{%
      \csname LTb\endcsname
      \put(35,1414){\rotatebox{-270}{\makebox(0,0){\strut{}Angular position [rad]}}}%
      \put(3809,98){\makebox(0,0){\strut{}Time [s]}}%
      \csname LTb\endcsname
      \put(6044,2247){\makebox(0,0)[l]{\strut{}$\theta_1$}}%
      \csname LTb\endcsname
      \put(6695,2247){\makebox(0,0)[l]{\strut{}$\theta_2$}}%
    }%
    \gplbacktext
    \put(0,0){\includegraphics[width={360.00bp},height={126.00bp}]{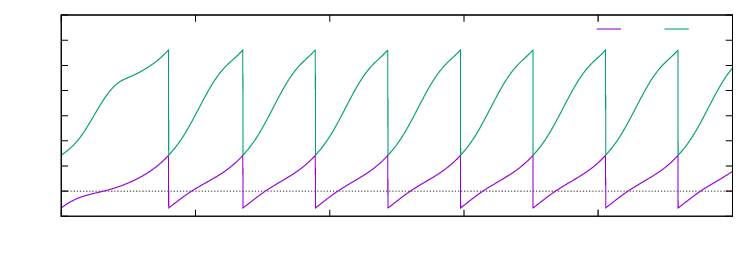}}%
    \gplfronttext
  \end{picture}%
\endgroup

%% file: fig01b.tex
\begingroup
  \makeatletter
  \providecommand\color[2][]{%
    \GenericError{(gnuplot) \space\space\space\@spaces}{%
      Package color not loaded in conjunction with
      terminal option `colourtext'%
    }{See the gnuplot documentation for explanation.%
    }{Either use 'blacktext' in gnuplot or load the package
      color.sty in LaTeX.}%
    \renewcommand\color[2][]{}%
  }%
  \providecommand\includegraphics[2][]{%
    \GenericError{(gnuplot) \space\space\space\@spaces}{%
      Package graphicx or graphics not loaded%
    }{See the gnuplot documentation for explanation.%
    }{The gnuplot epslatex terminal needs graphicx.sty or graphics.sty.}%
    \renewcommand\includegraphics[2][]{}%
  }%
  \providecommand\rotatebox[2]{#2}%
  \@ifundefined{ifGPcolor}{%
    \newif\ifGPcolor
    \GPcolortrue
  }{}%
  \@ifundefined{ifGPblacktext}{%
    \newif\ifGPblacktext
    \GPblacktexttrue
  }{}%
  \let\gplgaddtomacro\g@addto@macro
  \gdef\gplbacktext{}%
  \gdef\gplfronttext{}%
  \makeatother
  \ifGPblacktext
    \def\colorrgb#1{}%
    \def\colorgray#1{}%
  \else
    \ifGPcolor
      \def\colorrgb#1{\color[rgb]{#1}}%
      \def\colorgray#1{\color[gray]{#1}}%
      \expandafter\def\csname LTw\endcsname{\color{white}}%
      \expandafter\def\csname LTb\endcsname{\color{black}}%
      \expandafter\def\csname LTa\endcsname{\color{black}}%
      \expandafter\def\csname LT0\endcsname{\color[rgb]{1,0,0}}%
      \expandafter\def\csname LT1\endcsname{\color[rgb]{0,1,0}}%
      \expandafter\def\csname LT2\endcsname{\color[rgb]{0,0,1}}%
      \expandafter\def\csname LT3\endcsname{\color[rgb]{1,0,1}}%
      \expandafter\def\csname LT4\endcsname{\color[rgb]{0,1,1}}%
      \expandafter\def\csname LT5\endcsname{\color[rgb]{1,1,0}}%
      \expandafter\def\csname LT6\endcsname{\color[rgb]{0,0,0}}%
      \expandafter\def\csname LT7\endcsname{\color[rgb]{1,0.3,0}}%
      \expandafter\def\csname LT8\endcsname{\color[rgb]{0.5,0.5,0.5}}%
    \else
      \def\colorrgb#1{\color{black}}%
      \def\colorgray#1{\color[gray]{#1}}%
      \expandafter\def\csname LTw\endcsname{\color{white}}%
      \expandafter\def\csname LTb\endcsname{\color{black}}%
      \expandafter\def\csname LTa\endcsname{\color{black}}%
      \expandafter\def\csname LT0\endcsname{\color{black}}%
      \expandafter\def\csname LT1\endcsname{\color{black}}%
      \expandafter\def\csname LT2\endcsname{\color{black}}%
      \expandafter\def\csname LT3\endcsname{\color{black}}%
      \expandafter\def\csname LT4\endcsname{\color{black}}%
      \expandafter\def\csname LT5\endcsname{\color{black}}%
      \expandafter\def\csname LT6\endcsname{\color{black}}%
      \expandafter\def\csname LT7\endcsname{\color{black}}%
      \expandafter\def\csname LT8\endcsname{\color{black}}%
    \fi
  \fi
    \setlength{\unitlength}{0.0500bp}%
    \ifx\gptboxheight\undefined%
      \newlength{\gptboxheight}%
      \newlength{\gptboxwidth}%
      \newsavebox{\gptboxtext}%
    \fi%
    \setlength{\fboxrule}{0.5pt}%
    \setlength{\fboxsep}{1pt}%
    \definecolor{tbcol}{rgb}{1,1,1}%
\begin{picture}(7200.00,2520.00)%
    \gplgaddtomacro\gplbacktext{%
      \csname LTb\endcsname
      \put(504,448){\makebox(0,0)[r]{\strut{}$0.1$}}%
      \put(504,834){\makebox(0,0)[r]{\strut{}$0.15$}}%
      \put(504,1221){\makebox(0,0)[r]{\strut{}$0.2$}}%
      \put(504,1607){\makebox(0,0)[r]{\strut{}$0.25$}}%
      \put(504,1994){\makebox(0,0)[r]{\strut{}$0.3$}}%
      \put(504,2380){\makebox(0,0)[r]{\strut{}$0.35$}}%
      \put(588,308){\makebox(0,0){\strut{}$0$}}%
      \put(1877,308){\makebox(0,0){\strut{}$1$}}%
      \put(3165,308){\makebox(0,0){\strut{}$2$}}%
      \put(4454,308){\makebox(0,0){\strut{}$3$}}%
      \put(5742,308){\makebox(0,0){\strut{}$4$}}%
      \put(7031,308){\makebox(0,0){\strut{}$5$}}%
    }%
    \gplgaddtomacro\gplfronttext{%
      \csname LTb\endcsname
      \put(35,1414){\rotatebox{-270}{\makebox(0,0){\strut{}Length [m]}}}%
      \put(3809,98){\makebox(0,0){\strut{}Time [s]}}%
      \csname LTb\endcsname
      \put(6044,2247){\makebox(0,0)[l]{\strut{}$b_1$}}%
      \csname LTb\endcsname
      \put(6695,2247){\makebox(0,0)[l]{\strut{}$b_2$}}%
    }%
    \gplbacktext
    \put(0,0){\includegraphics[width={360.00bp},height={126.00bp}]{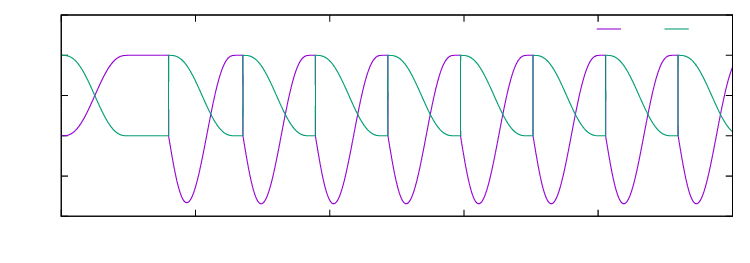}}%
    \gplfronttext
  \end{picture}%
\endgroup

%% file: fig01c.tex
\begingroup
  \makeatletter
  \providecommand\color[2][]{%
    \GenericError{(gnuplot) \space\space\space\@spaces}{%
      Package color not loaded in conjunction with
      terminal option `colourtext'%
    }{See the gnuplot documentation for explanation.%
    }{Either use 'blacktext' in gnuplot or load the package
      color.sty in LaTeX.}%
    \renewcommand\color[2][]{}%
  }%
  \providecommand\includegraphics[2][]{%
    \GenericError{(gnuplot) \space\space\space\@spaces}{%
      Package graphicx or graphics not loaded%
    }{See the gnuplot documentation for explanation.%
    }{The gnuplot epslatex terminal needs graphicx.sty or graphics.sty.}%
    \renewcommand\includegraphics[2][]{}%
  }%
  \providecommand\rotatebox[2]{#2}%
  \@ifundefined{ifGPcolor}{%
    \newif\ifGPcolor
    \GPcolortrue
  }{}%
  \@ifundefined{ifGPblacktext}{%
    \newif\ifGPblacktext
    \GPblacktexttrue
  }{}%
  \let\gplgaddtomacro\g@addto@macro
  \gdef\gplbacktext{}%
  \gdef\gplfronttext{}%
  \makeatother
  \ifGPblacktext
    \def\colorrgb#1{}%
    \def\colorgray#1{}%
  \else
    \ifGPcolor
      \def\colorrgb#1{\color[rgb]{#1}}%
      \def\colorgray#1{\color[gray]{#1}}%
      \expandafter\def\csname LTw\endcsname{\color{white}}%
      \expandafter\def\csname LTb\endcsname{\color{black}}%
      \expandafter\def\csname LTa\endcsname{\color{black}}%
      \expandafter\def\csname LT0\endcsname{\color[rgb]{1,0,0}}%
      \expandafter\def\csname LT1\endcsname{\color[rgb]{0,1,0}}%
      \expandafter\def\csname LT2\endcsname{\color[rgb]{0,0,1}}%
      \expandafter\def\csname LT3\endcsname{\color[rgb]{1,0,1}}%
      \expandafter\def\csname LT4\endcsname{\color[rgb]{0,1,1}}%
      \expandafter\def\csname LT5\endcsname{\color[rgb]{1,1,0}}%
      \expandafter\def\csname LT6\endcsname{\color[rgb]{0,0,0}}%
      \expandafter\def\csname LT7\endcsname{\color[rgb]{1,0.3,0}}%
      \expandafter\def\csname LT8\endcsname{\color[rgb]{0.5,0.5,0.5}}%
    \else
      \def\colorrgb#1{\color{black}}%
      \def\colorgray#1{\color[gray]{#1}}%
      \expandafter\def\csname LTw\endcsname{\color{white}}%
      \expandafter\def\csname LTb\endcsname{\color{black}}%
      \expandafter\def\csname LTa\endcsname{\color{black}}%
      \expandafter\def\csname LT0\endcsname{\color{black}}%
      \expandafter\def\csname LT1\endcsname{\color{black}}%
      \expandafter\def\csname LT2\endcsname{\color{black}}%
      \expandafter\def\csname LT3\endcsname{\color{black}}%
      \expandafter\def\csname LT4\endcsname{\color{black}}%
      \expandafter\def\csname LT5\endcsname{\color{black}}%
      \expandafter\def\csname LT6\endcsname{\color{black}}%
      \expandafter\def\csname LT7\endcsname{\color{black}}%
      \expandafter\def\csname LT8\endcsname{\color{black}}%
    \fi
  \fi
    \setlength{\unitlength}{0.0500bp}%
    \ifx\gptboxheight\undefined%
      \newlength{\gptboxheight}%
      \newlength{\gptboxwidth}%
      \newsavebox{\gptboxtext}%
    \fi%
    \setlength{\fboxrule}{0.5pt}%
    \setlength{\fboxsep}{1pt}%
    \definecolor{tbcol}{rgb}{1,1,1}%
\begin{picture}(7200.00,2520.00)%
    \gplgaddtomacro\gplbacktext{%
      \csname LTb\endcsname
      \put(504,448){\makebox(0,0)[r]{\strut{}$-20$}}%
      \put(504,770){\makebox(0,0)[r]{\strut{}$0$}}%
      \put(504,1092){\makebox(0,0)[r]{\strut{}$20$}}%
      \put(504,1414){\makebox(0,0)[r]{\strut{}$40$}}%
      \put(504,1736){\makebox(0,0)[r]{\strut{}$60$}}%
      \put(504,2058){\makebox(0,0)[r]{\strut{}$80$}}%
      \put(504,2380){\makebox(0,0)[r]{\strut{}$100$}}%
      \put(588,308){\makebox(0,0){\strut{}$0$}}%
      \put(1877,308){\makebox(0,0){\strut{}$1$}}%
      \put(3165,308){\makebox(0,0){\strut{}$2$}}%
      \put(4454,308){\makebox(0,0){\strut{}$3$}}%
      \put(5742,308){\makebox(0,0){\strut{}$4$}}%
      \put(7031,308){\makebox(0,0){\strut{}$5$}}%
    }%
    \gplgaddtomacro\gplfronttext{%
      \csname LTb\endcsname
      \put(35,1414){\rotatebox{-270}{\makebox(0,0){\strut{}Control input [N]}}}%
      \put(3809,98){\makebox(0,0){\strut{}Time [s]}}%
      \csname LTb\endcsname
      \put(6044,2247){\makebox(0,0)[l]{\strut{}$u_1$}}%
      \csname LTb\endcsname
      \put(6695,2247){\makebox(0,0)[l]{\strut{}$u_2$}}%
    }%
    \gplbacktext
    \put(0,0){\includegraphics[width={360.00bp},height={126.00bp}]{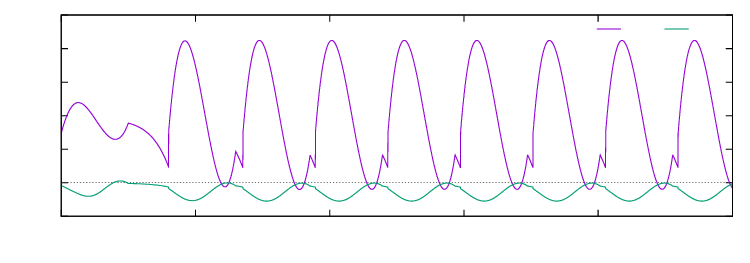}}%
    \gplfronttext
  \end{picture}%
\endgroup

%% file: fig01d.tex
\begingroup
  \makeatletter
  \providecommand\color[2][]{%
    \GenericError{(gnuplot) \space\space\space\@spaces}{%
      Package color not loaded in conjunction with
      terminal option `colourtext'%
    }{See the gnuplot documentation for explanation.%
    }{Either use 'blacktext' in gnuplot or load the package
      color.sty in LaTeX.}%
    \renewcommand\color[2][]{}%
  }%
  \providecommand\includegraphics[2][]{%
    \GenericError{(gnuplot) \space\space\space\@spaces}{%
      Package graphicx or graphics not loaded%
    }{See the gnuplot documentation for explanation.%
    }{The gnuplot epslatex terminal needs graphicx.sty or graphics.sty.}%
    \renewcommand\includegraphics[2][]{}%
  }%
  \providecommand\rotatebox[2]{#2}%
  \@ifundefined{ifGPcolor}{%
    \newif\ifGPcolor
    \GPcolortrue
  }{}%
  \@ifundefined{ifGPblacktext}{%
    \newif\ifGPblacktext
    \GPblacktexttrue
  }{}%
  \let\gplgaddtomacro\g@addto@macro
  \gdef\gplbacktext{}%
  \gdef\gplfronttext{}%
  \makeatother
  \ifGPblacktext
    \def\colorrgb#1{}%
    \def\colorgray#1{}%
  \else
    \ifGPcolor
      \def\colorrgb#1{\color[rgb]{#1}}%
      \def\colorgray#1{\color[gray]{#1}}%
      \expandafter\def\csname LTw\endcsname{\color{white}}%
      \expandafter\def\csname LTb\endcsname{\color{black}}%
      \expandafter\def\csname LTa\endcsname{\color{black}}%
      \expandafter\def\csname LT0\endcsname{\color[rgb]{1,0,0}}%
      \expandafter\def\csname LT1\endcsname{\color[rgb]{0,1,0}}%
      \expandafter\def\csname LT2\endcsname{\color[rgb]{0,0,1}}%
      \expandafter\def\csname LT3\endcsname{\color[rgb]{1,0,1}}%
      \expandafter\def\csname LT4\endcsname{\color[rgb]{0,1,1}}%
      \expandafter\def\csname LT5\endcsname{\color[rgb]{1,1,0}}%
      \expandafter\def\csname LT6\endcsname{\color[rgb]{0,0,0}}%
      \expandafter\def\csname LT7\endcsname{\color[rgb]{1,0.3,0}}%
      \expandafter\def\csname LT8\endcsname{\color[rgb]{0.5,0.5,0.5}}%
    \else
      \def\colorrgb#1{\color{black}}%
      \def\colorgray#1{\color[gray]{#1}}%
      \expandafter\def\csname LTw\endcsname{\color{white}}%
      \expandafter\def\csname LTb\endcsname{\color{black}}%
      \expandafter\def\csname LTa\endcsname{\color{black}}%
      \expandafter\def\csname LT0\endcsname{\color{black}}%
      \expandafter\def\csname LT1\endcsname{\color{black}}%
      \expandafter\def\csname LT2\endcsname{\color{black}}%
      \expandafter\def\csname LT3\endcsname{\color{black}}%
      \expandafter\def\csname LT4\endcsname{\color{black}}%
      \expandafter\def\csname LT5\endcsname{\color{black}}%
      \expandafter\def\csname LT6\endcsname{\color{black}}%
      \expandafter\def\csname LT7\endcsname{\color{black}}%
      \expandafter\def\csname LT8\endcsname{\color{black}}%
    \fi
  \fi
    \setlength{\unitlength}{0.0500bp}%
    \ifx\gptboxheight\undefined%
      \newlength{\gptboxheight}%
      \newlength{\gptboxwidth}%
      \newsavebox{\gptboxtext}%
    \fi%
    \setlength{\fboxrule}{0.5pt}%
    \setlength{\fboxsep}{1pt}%
    \definecolor{tbcol}{rgb}{1,1,1}%
\begin{picture}(7200.00,2520.00)%
    \gplgaddtomacro\gplbacktext{%
      \csname LTb\endcsname
      \put(504,448){\makebox(0,0)[r]{\strut{}$-3$}}%
      \put(504,770){\makebox(0,0)[r]{\strut{}$-2$}}%
      \put(504,1092){\makebox(0,0)[r]{\strut{}$-1$}}%
      \put(504,1414){\makebox(0,0)[r]{\strut{}$0$}}%
      \put(504,1736){\makebox(0,0)[r]{\strut{}$1$}}%
      \put(504,2058){\makebox(0,0)[r]{\strut{}$2$}}%
      \put(504,2380){\makebox(0,0)[r]{\strut{}$3$}}%
      \put(588,308){\makebox(0,0){\strut{}$0$}}%
      \put(1877,308){\makebox(0,0){\strut{}$1$}}%
      \put(3165,308){\makebox(0,0){\strut{}$2$}}%
      \put(4454,308){\makebox(0,0){\strut{}$3$}}%
      \put(5742,308){\makebox(0,0){\strut{}$4$}}%
      \put(7031,308){\makebox(0,0){\strut{}$5$}}%
    }%
    \gplgaddtomacro\gplfronttext{%
      \csname LTb\endcsname
      \put(35,1414){\rotatebox{-270}{\makebox(0,0){\strut{}Control input [N$\cdot$m]}}}%
      \put(3809,98){\makebox(0,0){\strut{}Time [s]}}%
    }%
    \gplbacktext
    \put(0,0){\includegraphics[width={360.00bp},height={126.00bp}]{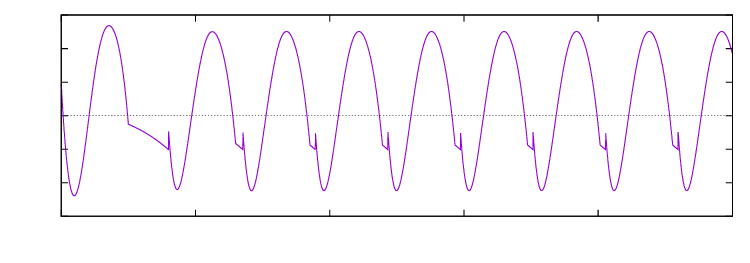}}%
    \gplfronttext
  \end{picture}%
\endgroup

%% file: fig01e.tex
\begingroup
  \makeatletter
  \providecommand\color[2][]{%
    \GenericError{(gnuplot) \space\space\space\@spaces}{%
      Package color not loaded in conjunction with
      terminal option `colourtext'%
    }{See the gnuplot documentation for explanation.%
    }{Either use 'blacktext' in gnuplot or load the package
      color.sty in LaTeX.}%
    \renewcommand\color[2][]{}%
  }%
  \providecommand\includegraphics[2][]{%
    \GenericError{(gnuplot) \space\space\space\@spaces}{%
      Package graphicx or graphics not loaded%
    }{See the gnuplot documentation for explanation.%
    }{The gnuplot epslatex terminal needs graphicx.sty or graphics.sty.}%
    \renewcommand\includegraphics[2][]{}%
  }%
  \providecommand\rotatebox[2]{#2}%
  \@ifundefined{ifGPcolor}{%
    \newif\ifGPcolor
    \GPcolortrue
  }{}%
  \@ifundefined{ifGPblacktext}{%
    \newif\ifGPblacktext
    \GPblacktexttrue
  }{}%
  \let\gplgaddtomacro\g@addto@macro
  \gdef\gplbacktext{}%
  \gdef\gplfronttext{}%
  \makeatother
  \ifGPblacktext
    \def\colorrgb#1{}%
    \def\colorgray#1{}%
  \else
    \ifGPcolor
      \def\colorrgb#1{\color[rgb]{#1}}%
      \def\colorgray#1{\color[gray]{#1}}%
      \expandafter\def\csname LTw\endcsname{\color{white}}%
      \expandafter\def\csname LTb\endcsname{\color{black}}%
      \expandafter\def\csname LTa\endcsname{\color{black}}%
      \expandafter\def\csname LT0\endcsname{\color[rgb]{1,0,0}}%
      \expandafter\def\csname LT1\endcsname{\color[rgb]{0,1,0}}%
      \expandafter\def\csname LT2\endcsname{\color[rgb]{0,0,1}}%
      \expandafter\def\csname LT3\endcsname{\color[rgb]{1,0,1}}%
      \expandafter\def\csname LT4\endcsname{\color[rgb]{0,1,1}}%
      \expandafter\def\csname LT5\endcsname{\color[rgb]{1,1,0}}%
      \expandafter\def\csname LT6\endcsname{\color[rgb]{0,0,0}}%
      \expandafter\def\csname LT7\endcsname{\color[rgb]{1,0.3,0}}%
      \expandafter\def\csname LT8\endcsname{\color[rgb]{0.5,0.5,0.5}}%
    \else
      \def\colorrgb#1{\color{black}}%
      \def\colorgray#1{\color[gray]{#1}}%
      \expandafter\def\csname LTw\endcsname{\color{white}}%
      \expandafter\def\csname LTb\endcsname{\color{black}}%
      \expandafter\def\csname LTa\endcsname{\color{black}}%
      \expandafter\def\csname LT0\endcsname{\color{black}}%
      \expandafter\def\csname LT1\endcsname{\color{black}}%
      \expandafter\def\csname LT2\endcsname{\color{black}}%
      \expandafter\def\csname LT3\endcsname{\color{black}}%
      \expandafter\def\csname LT4\endcsname{\color{black}}%
      \expandafter\def\csname LT5\endcsname{\color{black}}%
      \expandafter\def\csname LT6\endcsname{\color{black}}%
      \expandafter\def\csname LT7\endcsname{\color{black}}%
      \expandafter\def\csname LT8\endcsname{\color{black}}%
    \fi
  \fi
    \setlength{\unitlength}{0.0500bp}%
    \ifx\gptboxheight\undefined%
      \newlength{\gptboxheight}%
      \newlength{\gptboxwidth}%
      \newsavebox{\gptboxtext}%
    \fi%
    \setlength{\fboxrule}{0.5pt}%
    \setlength{\fboxsep}{1pt}%
    \definecolor{tbcol}{rgb}{1,1,1}%
\begin{picture}(7200.00,2520.00)%
    \gplgaddtomacro\gplbacktext{%
      \csname LTb\endcsname
      \put(504,448){\makebox(0,0)[r]{\strut{}$-20$}}%
      \put(504,770){\makebox(0,0)[r]{\strut{}$0$}}%
      \put(504,1092){\makebox(0,0)[r]{\strut{}$20$}}%
      \put(504,1414){\makebox(0,0)[r]{\strut{}$40$}}%
      \put(504,1736){\makebox(0,0)[r]{\strut{}$60$}}%
      \put(504,2058){\makebox(0,0)[r]{\strut{}$80$}}%
      \put(504,2380){\makebox(0,0)[r]{\strut{}$100$}}%
      \put(588,308){\makebox(0,0){\strut{}$0$}}%
      \put(1877,308){\makebox(0,0){\strut{}$1$}}%
      \put(3165,308){\makebox(0,0){\strut{}$2$}}%
      \put(4454,308){\makebox(0,0){\strut{}$3$}}%
      \put(5742,308){\makebox(0,0){\strut{}$4$}}%
      \put(7031,308){\makebox(0,0){\strut{}$5$}}%
    }%
    \gplgaddtomacro\gplfronttext{%
      \csname LTb\endcsname
      \put(35,1414){\rotatebox{-270}{\makebox(0,0){\strut{}Ground reaction force [N]}}}%
      \put(3809,98){\makebox(0,0){\strut{}Time [s]}}%
      \csname LTb\endcsname
      \put(6044,2247){\makebox(0,0)[l]{\strut{}$F_x$}}%
      \csname LTb\endcsname
      \put(6695,2247){\makebox(0,0)[l]{\strut{}$F_z$}}%
    }%
    \gplbacktext
    \put(0,0){\includegraphics[width={360.00bp},height={126.00bp}]{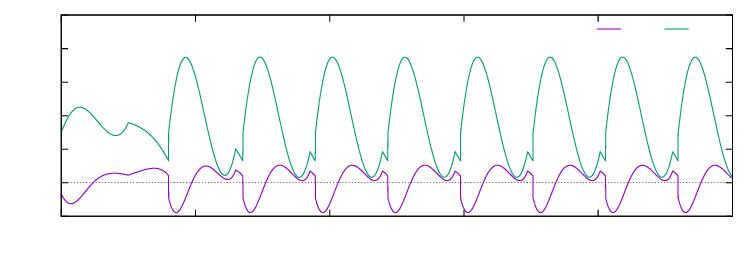}}%
    \gplfronttext
  \end{picture}%
\endgroup

%% file: fig02a.tex
\begingroup
  \makeatletter
  \providecommand\color[2][]{%
    \GenericError{(gnuplot) \space\space\space\@spaces}{%
      Package color not loaded in conjunction with
      terminal option `colourtext'%
    }{See the gnuplot documentation for explanation.%
    }{Either use 'blacktext' in gnuplot or load the package
      color.sty in LaTeX.}%
    \renewcommand\color[2][]{}%
  }%
  \providecommand\includegraphics[2][]{%
    \GenericError{(gnuplot) \space\space\space\@spaces}{%
      Package graphicx or graphics not loaded%
    }{See the gnuplot documentation for explanation.%
    }{The gnuplot epslatex terminal needs graphicx.sty or graphics.sty.}%
    \renewcommand\includegraphics[2][]{}%
  }%
  \providecommand\rotatebox[2]{#2}%
  \@ifundefined{ifGPcolor}{%
    \newif\ifGPcolor
    \GPcolortrue
  }{}%
  \@ifundefined{ifGPblacktext}{%
    \newif\ifGPblacktext
    \GPblacktexttrue
  }{}%
  \let\gplgaddtomacro\g@addto@macro
  \gdef\gplbacktext{}%
  \gdef\gplfronttext{}%
  \makeatother
  \ifGPblacktext
    \def\colorrgb#1{}%
    \def\colorgray#1{}%
  \else
    \ifGPcolor
      \def\colorrgb#1{\color[rgb]{#1}}%
      \def\colorgray#1{\color[gray]{#1}}%
      \expandafter\def\csname LTw\endcsname{\color{white}}%
      \expandafter\def\csname LTb\endcsname{\color{black}}%
      \expandafter\def\csname LTa\endcsname{\color{black}}%
      \expandafter\def\csname LT0\endcsname{\color[rgb]{1,0,0}}%
      \expandafter\def\csname LT1\endcsname{\color[rgb]{0,1,0}}%
      \expandafter\def\csname LT2\endcsname{\color[rgb]{0,0,1}}%
      \expandafter\def\csname LT3\endcsname{\color[rgb]{1,0,1}}%
      \expandafter\def\csname LT4\endcsname{\color[rgb]{0,1,1}}%
      \expandafter\def\csname LT5\endcsname{\color[rgb]{1,1,0}}%
      \expandafter\def\csname LT6\endcsname{\color[rgb]{0,0,0}}%
      \expandafter\def\csname LT7\endcsname{\color[rgb]{1,0.3,0}}%
      \expandafter\def\csname LT8\endcsname{\color[rgb]{0.5,0.5,0.5}}%
    \else
      \def\colorrgb#1{\color{black}}%
      \def\colorgray#1{\color[gray]{#1}}%
      \expandafter\def\csname LTw\endcsname{\color{white}}%
      \expandafter\def\csname LTb\endcsname{\color{black}}%
      \expandafter\def\csname LTa\endcsname{\color{black}}%
      \expandafter\def\csname LT0\endcsname{\color{black}}%
      \expandafter\def\csname LT1\endcsname{\color{black}}%
      \expandafter\def\csname LT2\endcsname{\color{black}}%
      \expandafter\def\csname LT3\endcsname{\color{black}}%
      \expandafter\def\csname LT4\endcsname{\color{black}}%
      \expandafter\def\csname LT5\endcsname{\color{black}}%
      \expandafter\def\csname LT6\endcsname{\color{black}}%
      \expandafter\def\csname LT7\endcsname{\color{black}}%
      \expandafter\def\csname LT8\endcsname{\color{black}}%
    \fi
  \fi
    \setlength{\unitlength}{0.0500bp}%
    \ifx\gptboxheight\undefined%
      \newlength{\gptboxheight}%
      \newlength{\gptboxwidth}%
      \newsavebox{\gptboxtext}%
    \fi%
    \setlength{\fboxrule}{0.5pt}%
    \setlength{\fboxsep}{1pt}%
    \definecolor{tbcol}{rgb}{1,1,1}%
\begin{picture}(7200.00,4536.00)%
    \gplgaddtomacro\gplbacktext{%
      \csname LTb\endcsname
      \put(504,448){\makebox(0,0)[r]{\strut{}$0.4$}}%
      \put(504,843){\makebox(0,0)[r]{\strut{}$0.5$}}%
      \put(504,1237){\makebox(0,0)[r]{\strut{}$0.6$}}%
      \put(504,1632){\makebox(0,0)[r]{\strut{}$0.7$}}%
      \put(504,2027){\makebox(0,0)[r]{\strut{}$0.8$}}%
      \put(504,2421){\makebox(0,0)[r]{\strut{}$0.9$}}%
      \put(504,2816){\makebox(0,0)[r]{\strut{}$1$}}%
      \put(504,3211){\makebox(0,0)[r]{\strut{}$1.1$}}%
      \put(504,3606){\makebox(0,0)[r]{\strut{}$1.2$}}%
      \put(504,4000){\makebox(0,0)[r]{\strut{}$1.3$}}%
      \put(504,4395){\makebox(0,0)[r]{\strut{}$1.4$}}%
      \put(588,308){\makebox(0,0){\strut{}$1$}}%
      \put(1174,308){\makebox(0,0){\strut{}$1.02$}}%
      \put(1759,308){\makebox(0,0){\strut{}$1.04$}}%
      \put(2345,308){\makebox(0,0){\strut{}$1.06$}}%
      \put(2931,308){\makebox(0,0){\strut{}$1.08$}}%
      \put(3517,308){\makebox(0,0){\strut{}$1.1$}}%
      \put(4102,308){\makebox(0,0){\strut{}$1.12$}}%
      \put(4688,308){\makebox(0,0){\strut{}$1.14$}}%
      \put(5274,308){\makebox(0,0){\strut{}$1.16$}}%
      \put(5860,308){\makebox(0,0){\strut{}$1.18$}}%
      \put(6445,308){\makebox(0,0){\strut{}$1.2$}}%
      \put(7031,308){\makebox(0,0){\strut{}$1.22$}}%
    }%
    \gplgaddtomacro\gplfronttext{%
      \csname LTb\endcsname
      \put(-49,2421){\rotatebox{-270}{\makebox(0,0){\strut{}Step period [s]}}}%
      \put(3809,98){\makebox(0,0){\strut{}$\alpha$ [rad]}}%
      \csname LTb\endcsname
      \put(1071,4157){\makebox(0,0)[l]{\strut{}$T_{\rm set} = 0.44$}}%
      \csname LTb\endcsname
      \put(1071,3807){\makebox(0,0)[l]{\strut{}$T_{\rm set} = 0.46$}}%
      \csname LTb\endcsname
      \put(1071,3457){\makebox(0,0)[l]{\strut{}$T_{\rm set} = 0.48$}}%
      \csname LTb\endcsname
      \put(1071,3107){\makebox(0,0)[l]{\strut{}$T_{\rm set} = 0.50$}}%
      \csname LTb\endcsname
      \put(2562,4157){\makebox(0,0)[l]{\strut{}$T_{\rm set} = 0.52$}}%
      \csname LTb\endcsname
      \put(2562,3807){\makebox(0,0)[l]{\strut{}$T_{\rm set} = 0.54$}}%
      \csname LTb\endcsname
      \put(2562,3457){\makebox(0,0)[l]{\strut{}$T_{\rm set} = 0.56$}}%
    }%
    \gplbacktext
    \put(0,0){\includegraphics[width={360.00bp},height={226.80bp}]{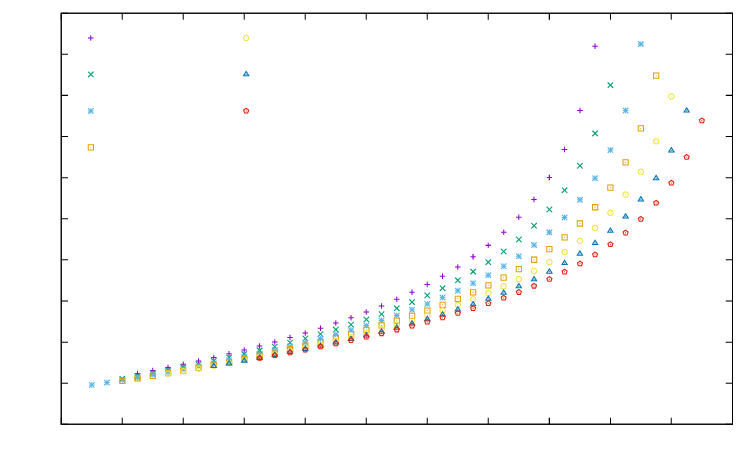}}%
    \gplfronttext
  \end{picture}%
\endgroup

%% file: fig02c.tex
\begingroup
  \makeatletter
  \providecommand\color[2][]{%
    \GenericError{(gnuplot) \space\space\space\@spaces}{%
      Package color not loaded in conjunction with
      terminal option `colourtext'%
    }{See the gnuplot documentation for explanation.%
    }{Either use 'blacktext' in gnuplot or load the package
      color.sty in LaTeX.}%
    \renewcommand\color[2][]{}%
  }%
  \providecommand\includegraphics[2][]{%
    \GenericError{(gnuplot) \space\space\space\@spaces}{%
      Package graphicx or graphics not loaded%
    }{See the gnuplot documentation for explanation.%
    }{The gnuplot epslatex terminal needs graphicx.sty or graphics.sty.}%
    \renewcommand\includegraphics[2][]{}%
  }%
  \providecommand\rotatebox[2]{#2}%
  \@ifundefined{ifGPcolor}{%
    \newif\ifGPcolor
    \GPcolortrue
  }{}%
  \@ifundefined{ifGPblacktext}{%
    \newif\ifGPblacktext
    \GPblacktexttrue
  }{}%
  \let\gplgaddtomacro\g@addto@macro
  \gdef\gplbacktext{}%
  \gdef\gplfronttext{}%
  \makeatother
  \ifGPblacktext
    \def\colorrgb#1{}%
    \def\colorgray#1{}%
  \else
    \ifGPcolor
      \def\colorrgb#1{\color[rgb]{#1}}%
      \def\colorgray#1{\color[gray]{#1}}%
      \expandafter\def\csname LTw\endcsname{\color{white}}%
      \expandafter\def\csname LTb\endcsname{\color{black}}%
      \expandafter\def\csname LTa\endcsname{\color{black}}%
      \expandafter\def\csname LT0\endcsname{\color[rgb]{1,0,0}}%
      \expandafter\def\csname LT1\endcsname{\color[rgb]{0,1,0}}%
      \expandafter\def\csname LT2\endcsname{\color[rgb]{0,0,1}}%
      \expandafter\def\csname LT3\endcsname{\color[rgb]{1,0,1}}%
      \expandafter\def\csname LT4\endcsname{\color[rgb]{0,1,1}}%
      \expandafter\def\csname LT5\endcsname{\color[rgb]{1,1,0}}%
      \expandafter\def\csname LT6\endcsname{\color[rgb]{0,0,0}}%
      \expandafter\def\csname LT7\endcsname{\color[rgb]{1,0.3,0}}%
      \expandafter\def\csname LT8\endcsname{\color[rgb]{0.5,0.5,0.5}}%
    \else
      \def\colorrgb#1{\color{black}}%
      \def\colorgray#1{\color[gray]{#1}}%
      \expandafter\def\csname LTw\endcsname{\color{white}}%
      \expandafter\def\csname LTb\endcsname{\color{black}}%
      \expandafter\def\csname LTa\endcsname{\color{black}}%
      \expandafter\def\csname LT0\endcsname{\color{black}}%
      \expandafter\def\csname LT1\endcsname{\color{black}}%
      \expandafter\def\csname LT2\endcsname{\color{black}}%
      \expandafter\def\csname LT3\endcsname{\color{black}}%
      \expandafter\def\csname LT4\endcsname{\color{black}}%
      \expandafter\def\csname LT5\endcsname{\color{black}}%
      \expandafter\def\csname LT6\endcsname{\color{black}}%
      \expandafter\def\csname LT7\endcsname{\color{black}}%
      \expandafter\def\csname LT8\endcsname{\color{black}}%
    \fi
  \fi
    \setlength{\unitlength}{0.0500bp}%
    \ifx\gptboxheight\undefined%
      \newlength{\gptboxheight}%
      \newlength{\gptboxwidth}%
      \newsavebox{\gptboxtext}%
    \fi%
    \setlength{\fboxrule}{0.5pt}%
    \setlength{\fboxsep}{1pt}%
    \definecolor{tbcol}{rgb}{1,1,1}%
\begin{picture}(7200.00,4536.00)%
    \gplgaddtomacro\gplbacktext{%
      \csname LTb\endcsname
      \put(504,448){\makebox(0,0)[r]{\strut{}$0.3$}}%
      \put(504,1106){\makebox(0,0)[r]{\strut{}$0.4$}}%
      \put(504,1764){\makebox(0,0)[r]{\strut{}$0.5$}}%
      \put(504,2422){\makebox(0,0)[r]{\strut{}$0.6$}}%
      \put(504,3079){\makebox(0,0)[r]{\strut{}$0.7$}}%
      \put(504,3737){\makebox(0,0)[r]{\strut{}$0.8$}}%
      \put(504,4395){\makebox(0,0)[r]{\strut{}$0.9$}}%
      \put(588,308){\makebox(0,0){\strut{}$1$}}%
      \put(1174,308){\makebox(0,0){\strut{}$1.02$}}%
      \put(1759,308){\makebox(0,0){\strut{}$1.04$}}%
      \put(2345,308){\makebox(0,0){\strut{}$1.06$}}%
      \put(2931,308){\makebox(0,0){\strut{}$1.08$}}%
      \put(3517,308){\makebox(0,0){\strut{}$1.1$}}%
      \put(4102,308){\makebox(0,0){\strut{}$1.12$}}%
      \put(4688,308){\makebox(0,0){\strut{}$1.14$}}%
      \put(5274,308){\makebox(0,0){\strut{}$1.16$}}%
      \put(5860,308){\makebox(0,0){\strut{}$1.18$}}%
      \put(6445,308){\makebox(0,0){\strut{}$1.2$}}%
      \put(7031,308){\makebox(0,0){\strut{}$1.22$}}%
    }%
    \gplgaddtomacro\gplfronttext{%
      \csname LTb\endcsname
      \put(-49,2421){\rotatebox{-270}{\makebox(0,0){\strut{}Walking speed [m/s]}}}%
      \put(3809,98){\makebox(0,0){\strut{}$\alpha$ [rad]}}%
      \csname LTb\endcsname
      \put(1071,1736){\makebox(0,0)[l]{\strut{}$T_{\rm set} = 0.44$}}%
      \csname LTb\endcsname
      \put(1071,1386){\makebox(0,0)[l]{\strut{}$T_{\rm set} = 0.46$}}%
      \csname LTb\endcsname
      \put(1071,1036){\makebox(0,0)[l]{\strut{}$T_{\rm set} = 0.48$}}%
      \csname LTb\endcsname
      \put(1071,686){\makebox(0,0)[l]{\strut{}$T_{\rm set} = 0.50$}}%
      \csname LTb\endcsname
      \put(2562,1736){\makebox(0,0)[l]{\strut{}$T_{\rm set} = 0.52$}}%
      \csname LTb\endcsname
      \put(2562,1386){\makebox(0,0)[l]{\strut{}$T_{\rm set} = 0.54$}}%
      \csname LTb\endcsname
      \put(2562,1036){\makebox(0,0)[l]{\strut{}$T_{\rm set} = 0.56$}}%
    }%
    \gplbacktext
    \put(0,0){\includegraphics[width={360.00bp},height={226.80bp}]{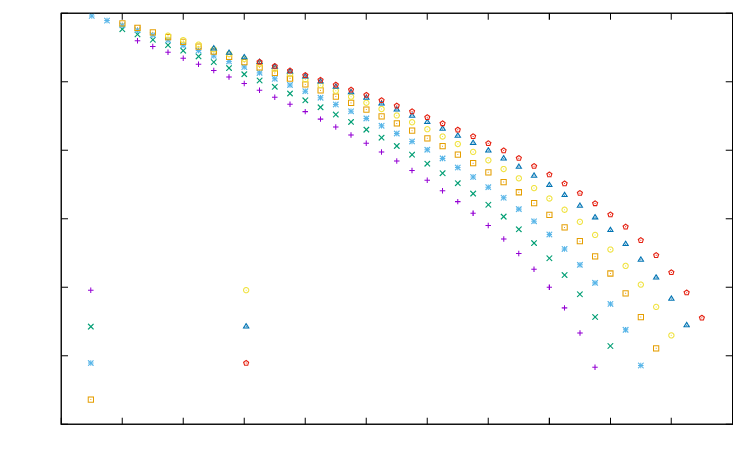}}%
    \gplfronttext
  \end{picture}%
\endgroup

%% file: fig02d.tex
\begingroup
  \makeatletter
  \providecommand\color[2][]{%
    \GenericError{(gnuplot) \space\space\space\@spaces}{%
      Package color not loaded in conjunction with
      terminal option `colourtext'%
    }{See the gnuplot documentation for explanation.%
    }{Either use 'blacktext' in gnuplot or load the package
      color.sty in LaTeX.}%
    \renewcommand\color[2][]{}%
  }%
  \providecommand\includegraphics[2][]{%
    \GenericError{(gnuplot) \space\space\space\@spaces}{%
      Package graphicx or graphics not loaded%
    }{See the gnuplot documentation for explanation.%
    }{The gnuplot epslatex terminal needs graphicx.sty or graphics.sty.}%
    \renewcommand\includegraphics[2][]{}%
  }%
  \providecommand\rotatebox[2]{#2}%
  \@ifundefined{ifGPcolor}{%
    \newif\ifGPcolor
    \GPcolortrue
  }{}%
  \@ifundefined{ifGPblacktext}{%
    \newif\ifGPblacktext
    \GPblacktexttrue
  }{}%
  \let\gplgaddtomacro\g@addto@macro
  \gdef\gplbacktext{}%
  \gdef\gplfronttext{}%
  \makeatother
  \ifGPblacktext
    \def\colorrgb#1{}%
    \def\colorgray#1{}%
  \else
    \ifGPcolor
      \def\colorrgb#1{\color[rgb]{#1}}%
      \def\colorgray#1{\color[gray]{#1}}%
      \expandafter\def\csname LTw\endcsname{\color{white}}%
      \expandafter\def\csname LTb\endcsname{\color{black}}%
      \expandafter\def\csname LTa\endcsname{\color{black}}%
      \expandafter\def\csname LT0\endcsname{\color[rgb]{1,0,0}}%
      \expandafter\def\csname LT1\endcsname{\color[rgb]{0,1,0}}%
      \expandafter\def\csname LT2\endcsname{\color[rgb]{0,0,1}}%
      \expandafter\def\csname LT3\endcsname{\color[rgb]{1,0,1}}%
      \expandafter\def\csname LT4\endcsname{\color[rgb]{0,1,1}}%
      \expandafter\def\csname LT5\endcsname{\color[rgb]{1,1,0}}%
      \expandafter\def\csname LT6\endcsname{\color[rgb]{0,0,0}}%
      \expandafter\def\csname LT7\endcsname{\color[rgb]{1,0.3,0}}%
      \expandafter\def\csname LT8\endcsname{\color[rgb]{0.5,0.5,0.5}}%
    \else
      \def\colorrgb#1{\color{black}}%
      \def\colorgray#1{\color[gray]{#1}}%
      \expandafter\def\csname LTw\endcsname{\color{white}}%
      \expandafter\def\csname LTb\endcsname{\color{black}}%
      \expandafter\def\csname LTa\endcsname{\color{black}}%
      \expandafter\def\csname LT0\endcsname{\color{black}}%
      \expandafter\def\csname LT1\endcsname{\color{black}}%
      \expandafter\def\csname LT2\endcsname{\color{black}}%
      \expandafter\def\csname LT3\endcsname{\color{black}}%
      \expandafter\def\csname LT4\endcsname{\color{black}}%
      \expandafter\def\csname LT5\endcsname{\color{black}}%
      \expandafter\def\csname LT6\endcsname{\color{black}}%
      \expandafter\def\csname LT7\endcsname{\color{black}}%
      \expandafter\def\csname LT8\endcsname{\color{black}}%
    \fi
  \fi
    \setlength{\unitlength}{0.0500bp}%
    \ifx\gptboxheight\undefined%
      \newlength{\gptboxheight}%
      \newlength{\gptboxwidth}%
      \newsavebox{\gptboxtext}%
    \fi%
    \setlength{\fboxrule}{0.5pt}%
    \setlength{\fboxsep}{1pt}%
    \definecolor{tbcol}{rgb}{1,1,1}%
\begin{picture}(7200.00,4536.00)%
    \gplgaddtomacro\gplbacktext{%
      \csname LTb\endcsname
      \put(504,448){\makebox(0,0)[r]{\strut{}$0.68$}}%
      \put(504,1012){\makebox(0,0)[r]{\strut{}$0.7$}}%
      \put(504,1576){\makebox(0,0)[r]{\strut{}$0.72$}}%
      \put(504,2140){\makebox(0,0)[r]{\strut{}$0.74$}}%
      \put(504,2703){\makebox(0,0)[r]{\strut{}$0.76$}}%
      \put(504,3267){\makebox(0,0)[r]{\strut{}$0.78$}}%
      \put(504,3831){\makebox(0,0)[r]{\strut{}$0.8$}}%
      \put(504,4395){\makebox(0,0)[r]{\strut{}$0.82$}}%
      \put(588,308){\makebox(0,0){\strut{}$1$}}%
      \put(1174,308){\makebox(0,0){\strut{}$1.02$}}%
      \put(1759,308){\makebox(0,0){\strut{}$1.04$}}%
      \put(2345,308){\makebox(0,0){\strut{}$1.06$}}%
      \put(2931,308){\makebox(0,0){\strut{}$1.08$}}%
      \put(3517,308){\makebox(0,0){\strut{}$1.1$}}%
      \put(4102,308){\makebox(0,0){\strut{}$1.12$}}%
      \put(4688,308){\makebox(0,0){\strut{}$1.14$}}%
      \put(5274,308){\makebox(0,0){\strut{}$1.16$}}%
      \put(5860,308){\makebox(0,0){\strut{}$1.18$}}%
      \put(6445,308){\makebox(0,0){\strut{}$1.2$}}%
      \put(7031,308){\makebox(0,0){\strut{}$1.22$}}%
    }%
    \gplgaddtomacro\gplfronttext{%
      \csname LTb\endcsname
      \put(-49,2421){\rotatebox{-270}{\makebox(0,0){\strut{}Specific resistance [-]}}}%
      \put(3809,98){\makebox(0,0){\strut{}$\alpha$ [rad]}}%
      \csname LTb\endcsname
      \put(1071,1736){\makebox(0,0)[l]{\strut{}$T_{\rm set} = 0.44$}}%
      \csname LTb\endcsname
      \put(1071,1386){\makebox(0,0)[l]{\strut{}$T_{\rm set} = 0.46$}}%
      \csname LTb\endcsname
      \put(1071,1036){\makebox(0,0)[l]{\strut{}$T_{\rm set} = 0.48$}}%
      \csname LTb\endcsname
      \put(1071,686){\makebox(0,0)[l]{\strut{}$T_{\rm set} = 0.50$}}%
      \csname LTb\endcsname
      \put(2562,1736){\makebox(0,0)[l]{\strut{}$T_{\rm set} = 0.52$}}%
      \csname LTb\endcsname
      \put(2562,1386){\makebox(0,0)[l]{\strut{}$T_{\rm set} = 0.54$}}%
      \csname LTb\endcsname
      \put(2562,1036){\makebox(0,0)[l]{\strut{}$T_{\rm set} = 0.56$}}%
    }%
    \gplbacktext
    \put(0,0){\includegraphics[width={360.00bp},height={226.80bp}]{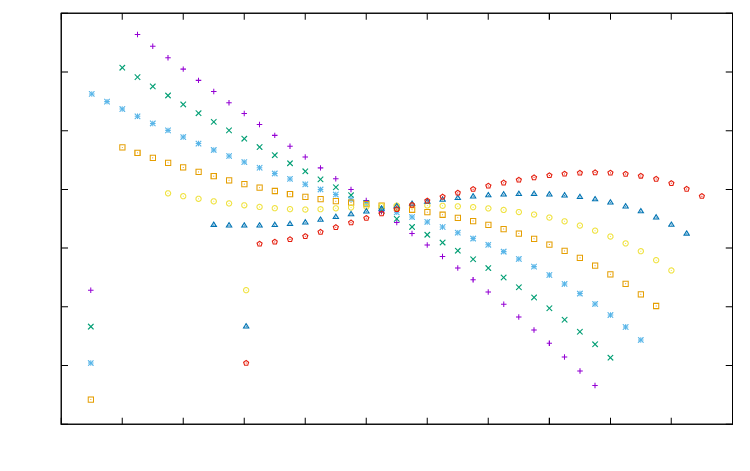}}%
    \gplfronttext
  \end{picture}%
\endgroup

%% file: sec5.tex
\section{CONCLUSION AND FUTURE WORK}

In this paper, we proposed the model of a planar X-shaped walker with telescopic leg frames, designed the output-following control system that makes the leg extension/contraction lengths and relative hip-joint angle follow their desired-time trajectories, and numerically showed that generating a stable wheel gait on a horizontal plane is possible by asymmetrizing the impact posture in the anteroposterior direction. By setting $\alpha$ to a smaller value and making the robot walk with a shorter step length, the walking speed increases, but the energy efficiency does not necessarily improve, and there is also a problem that the settling-time condition cannot be met and the vertical ground reaction force becomes negative during motion.

The robot model treated in this paper has a special property in that its entire COM is always located at the same position as the hip joint, so it may be easier to mathematically consider the relationship between the asymmetric impact posture, restored mechanical energy, and effect of parametric excitation \cite{Dong,Li}. The physical meaning of the robot equation of motion is equivalent to a 2-DOF system in which a disk with variable inertia is attached to an inverted pendulum with variable inertia. From this perspective, we will further investigate the mathematical meaning of the equations and propose control laws based on the understanding. We would like to complete the experimental machine currently under development as soon as possible and report the results of basic experiments in a future paper.

%% file: main.bbl
\begin{thebibliography}{10}
\bibitem{Kieffer}
J. Kieffer and R. Bale, ``Walking viability and gait synthesis for a novel class of dynamically-simple bipeds,'' {\it Informatica}, vol. 17, no. 2, pp. 145--155, 1993.
\bibitem{Spong}
M. W. Spong, R. Lozano and R. Mahony, ``An almost linear biped,'' {\it Proc. of the 39th IEEE Conf. on Decision and Control}, pp. 4803--4808, 2000.
\bibitem{Spong2}
T. G. McGee and M. W. Spong, ``Trajectory planning and control of a novel walking biped,'' {\it Proc. of the IEEE Int. Conf. on Control Applications}, pp. 1099--1104, 2001.
\bibitem{ARM2023}
F. Asano and C. Yan, ``Low-speed limit cycle walking of planar X-shaped bipedal robot with special properties,'' {\it Proc. of the 8th IEEE Int. Conf. on Advanced Robotics and Mechatronics}, pp. 43--48, 2023.
\bibitem{ICRA2024}
F. Asano, T. Sedoguchi and C. Yan, ``Generation of steady wheel gait for planar X-shaped walker with reaction wheel,'' {\it Proc. of the IEEE Int. Conf. on Robotics and Automation}, pp. 5766--5772, 2024.
\bibitem{Hu2009}
F. Asano, ``Dynamic gait generation of telescopic-legged rimless wheel based on asymmetric impact posture,'' {\it Proc. of the 9th IEEE-RAS Int. Conf. on Humanoid Robots}, pp. 68--73, 2009.
\bibitem{IROS2010}
F. Asano, ``High-speed biped gait generation based on asymmetrization of impact posture using telescopic legs,'' {\it Proc. of the IEEE/RSJ Int. Conf. on Intelligent Robots and Systems}, pp. 4477--4482, 2010.
\bibitem{Dong}
H. Dong, M. Zhao and N. Zhang, ``High-speed and energy-efficient biped locomotion based on virtual slope walking,'' {\it Autonomous Robots}, vol. 30, no. 2, pp. 199--216, 2011.
\bibitem{Li}
Z. Li, K. Deng and M. Zhao, ``Powered walking based on the passive dynamic principles: A virtual slope walking approach,'' {\it Proc. of the 14th IEEE-RAS Int. Conf. on Humanoid Robots}, pp. 394--400, 2014.
\bibitem{Grizzle}
E. R. Westervelt, J. W. Grizzle, C. Chevallereau, J. H. Choi, and B. Morris, {\it Feedback Control of Dynamic Bipedal Robot Locomotion}, CRC Press, 2007.
\end{thebibliography}
